\documentclass[11pt]{article}
\usepackage[a4paper,margin=1in]{geometry}
\usepackage[utf8]{inputenc}
\usepackage[T1]{fontenc}
\usepackage{mathptmx}
\usepackage{amsmath,amssymb,amsthm}
\usepackage{graphicx}
\usepackage{booktabs}
\usepackage{algorithm}
\usepackage{algpseudocode}
\usepackage{enumitem}
\usepackage{caption}
\usepackage{subcaption}
\usepackage[numbers]{natbib}
\usepackage{microtype}
\usepackage{hyperref}
\hypersetup{colorlinks=true,linkcolor=blue,citecolor=blue,urlcolor=black}

\theoremstyle{plain}
\newtheorem{theorem}{Theorem}
\newtheorem{lemma}[theorem]{Lemma}
\newtheorem{proposition}[theorem]{Proposition}
\newtheorem{corollary}[theorem]{Corollary}
\theoremstyle{definition}
\newtheorem{definition}[theorem]{Definition}
\theoremstyle{remark}
\newtheorem{remark}[theorem]{Remark}

\newcommand{\tr}{\operatorname{tr}}
\newcommand{\one}{\mathbf 1}
\newcommand{\B}{\mathcal B_N}
\newcommand{\Perm}{\mathcal P_N}
\newcommand{\Orth}{\mathrm{O}(N)}
\newcommand{\BW}{\mathrm{BW}}
\newcommand{\dlin}{d_{\mathrm{lin}}}
\newcommand{\dF}{d_{F}}
\newcommand{\dmin}{d_{\min}}
\newcommand{\R}{\mathbb R}
\newcommand{\E}{\mathbb E}
\newcommand{\Sig}{\Sigma}
\DeclareMathOperator*{\argmin}{arg\,min}
\DeclareMathOperator*{\argmax}{arg\,max}

\title{Linear graph optimal transport: theoretical guarantees and applications to graph comparison}

\author{%
Dai Hai Nguyen\thanks{Graduate School of Information Science and Technology, Hokkaido University, Sapporo, Japan. Corresponding author: Dai Hai Nguyen, Email:\texttt{hai@ist.hokudai.ac.jp} or \texttt{haidnguyen0909@gmail.com}}
\and Jinchuan Liao\footnotemark[1]
\and Hiroshi Mamitsuka\thanks{Bioinformatics Center, Kyoto University, Uji, Japan.}
\and Atsuyoshi Nakamura\footnotemark[1]}
\date{}

\begin{document}
\maketitle
\begin{abstract}
Graph optimal transport (GOT) and its filtered extension fGOT compare graphs through the Bures--Wasserstein distance between Gaussian distributions associated with the graphs, thereby capturing global spectral structure. However, pairwise node alignment is computationally expensive, and the resulting distances do not generally induce positive-definite kernels. We propose \textbf{linear fGOT}, which aligns each graph once to a common reference and embeds it in the tangent space of the Bures--Wasserstein geometry at that reference. This construction yields a Euclidean distance and positive-definite kernels, while reducing the number of alignment problems from quadratic to linear in the number of graphs. We define the linearization error as the difference between the linear fGOT and fGOT distances, establish a sandwich inequality relating the two distances, and bound the linearization error in terms of the graphs' distances to the reference. We also develop a Frank--Wolfe method for graph alignment based on a concave objective, which also handles node features, and construct the reference using Bures--Wasserstein barycenters, with an extension to multiple references. Experiments on synthetic and benchmark datasets show that linear fGOT closely preserves pairwise fGOT distances (Spearman correlation: 0.95--0.999) while being 17--110 times faster, with similar classification and clustering accuracy.
\end{abstract}

\section{Introduction}\label{sec:intro}

Graphs are widely used to represent relational data in bioinformatics
\cite{kriege2020survey,nguyen2019recent}, cheminformatics
\cite{trinajstic2018chemical}, and social network analysis
\cite{tabassum2018social}. A central problem in graph learning is to compare
graphs in a way that captures their structural properties while remaining
computationally tractable. Classical graph kernels, including random-walk
\cite{xia2019random}, shortest-path \cite{borgwardt2005shortest}, and
Weisfeiler--Lehman subtree kernels \cite{shervashidze2011weisfeiler}, address this
problem by decomposing graphs into substructures and aggregating their
similarities. More broadly, graph-learning methods use kernels, distances,
and latent representations to quantify graph similarity
\cite{vishwanathan2010graph,togninalli2019wasserstein,nguyen2017semi,
wu2020comprehensive,nguyen2022generating,nguyen2019adaptive,nguyen2018simple}.

Optimal transport (OT) \cite{villani2021topics} provides a principled
framework for comparing probability distributions. OT-based graph distances
typically represent graphs as distributions over node features or embeddings
and use transport plans to align their nodes
\cite{togninalli2019wasserstein,nguyen2021learning,
nguyen2023linear,vayer2020fused}. These methods have been successfully applied
to graph classification and clustering. However, many rely on node-level cost
matrices and thus primarily capture local neighbourhood information,
potentially overlooking global structural properties
\cite{petric2019got}.

Graph optimal transport (GOT) \cite{petric2019got} takes a complementary
approach by representing each graph as a zero-mean Gaussian distribution
whose covariance is derived from the pseudoinverse of its graph Laplacian.
Graphs are then compared using the Bures--Wasserstein (BW) distance
\cite{bhatia2019bures} between Gaussian distributions. The filtered graph optimal transport (fGOT)
distance \cite{maretic2022fgot} generalizes this construction. Specifically,
for a graph with Laplacian $L$, it uses the Gaussian distribution
$\mathcal N(0,g(L)^2)$, where $g$ is a positive spectral filter that controls
the structural scales captured by the graph representation. When the nodes
of two graphs are not in correspondence, fGOT minimizes the BW distance over
permutation alignments:
\begin{equation}\label{eq:fgot-intro}
\dF(i,j)=\min_{P\in\Perm}\BW\bigl(G_i^2,\;P^\top G_j^2P\bigr),
\qquad G_i=g(L_i).
\end{equation}
This alignment problem is computationally demanding because the permutation
matrix appears inside the matrix square root. The resulting optimization is
a quadratic-assignment-type problem. To address this difficulty,
\citet{maretic2022fgot} introduce sfGOT, which optimizes a tractable
upper-bound surrogate over doubly stochastic alignment plans using
stochastic mirror descent. Despite these developments, fGOT has two
important limitations. First, minimizing over node alignments does not
generally preserve positive definiteness, so the resulting distances do not
automatically induce valid positive-definite kernels for kernel-based
learning. Second, computing all pairwise distances among $n$ graphs requires
$n(n-1)/2$ alignment problems, making the approach computationally
expensive for large-scale datasets.

We address these limitations by introducing \textbf{linear fGOT}, a
reference-based linearization of fGOT inspired by linear OT
\cite{wang2013linear,nguyen2023linear}. Each graph is represented by the
covariance $G_i^2$ of its filtered graph signals and aligned once to a
common reference covariance $\Sig_0$. The aligned covariance is then mapped
to a tangent vector $v_i$ at $\Sig_0$ through the optimal transport map from
$\mathcal N(0,\Sig_0)$. In BW geometry, this map admits a closed-form
expression, and the corresponding logarithmic and exponential maps are
available explicitly
\cite{takatsu2010wasserstein,bhatia2019bures}. The resulting embeddings
belong to a common Euclidean space, where the distance between two graphs
is given by the Frobenius distance $\|v_i-v_j\|_F$. Consequently, linear
fGOT (i) retains the global spectral representation of fGOT; (ii) provides
an explicit Euclidean embedding, inducing positive-definite linear and
Gaussian kernels; and (iii) reduces the number of alignment problems from
$n(n-1)/2$ pairwise alignments to $n$ alignments with the common reference.

In summary, our contributions are as follows.
\begin{enumerate}
\item \textbf{Linearization-error bounds (Section~\ref{sec:linear}).}
We establish a sandwich inequality showing that, under any pair of
permutation alignments, linear fGOT does not underestimate fGOT. Under
optimal permutation alignments, we further bound the linearization error
by twice the smaller of the two distances to the reference. For general
doubly stochastic alignment plans, linear fGOT may underestimate fGOT.
We quantify this underestimation through a softness term that measures the filtered
spectral energy discarded by the alignment plan.

\item \textbf{Alignment objective and algorithm (Section~\ref{sec:fw}).}
We derive a concave alignment objective whose global minimum over the
Birkhoff polytope is attained at a permutation matrix. To approximately
solve this problem, we develop a multi-start Frank--Wolfe heuristic based
on alternating orthogonal Procrustes and linear-assignment steps. We also analyze the limitations of Sinkhorn-based soft alignment.

\item \textbf{Reference construction (Section~\ref{sec:barycenter}).}
We construct a reference using the BW barycenter of the aligned graphs
and show that the alternating alignment--barycenter procedure monotonically
decreases the associated error-bound objective. We further extend this
construction to multiple references.

\item \textbf{Empirical evaluation (Section~\ref{sec:experiments}).}
We conduct extensive experiments on synthetic and real-world datasets to compare linear fGOT and fGOT, and evaluate their classification and clustering performance.%
\end{enumerate}

\section{Related work}\label{sec:related}

\paragraph{Optimal transport distances between graphs.}
Optimal transport (OT) distances between graphs can be broadly divided into two families. The first compares graphs through their node-level features and intra-graph structure matrices using the Wasserstein distance \citep{nguyen2021learning,togninalli2019wasserstein}, the Gromov--Wasserstein (GW) distance \citep{peyre2016gromov}, and its fused variant \citep{vayer2020fused,nguyen2023linear}. These approaches typically formulate non-convex optimization problems over transport couplings and solve them using conditional gradient or entropic methods.

The second family, to which our work belongs, represents graphs as Gaussian graph signals and compares their covariance matrices using the Bures--Wasserstein (BW) distance after aligning their nodes. In particular, GOT uses the covariance $L^\dagger$ \citep{petric2019got}, fGOT generalizes this construction through spectral filters $g(L)$ \citep{maretic2022fgot}. Both families involve solving a costly alignment problem for each pair of graphs. Consequently, computing all pairwise distances among $n$ graphs generally requires $\mathcal{O}(n^2)$ such problems. Reducing this quadratic computational cost motivates our work.

\paragraph{Linear optimal transport.}
Linear OT \citep{wang2013linear} provides a reference-based approach to approximating Wasserstein distances in a Euclidean space. Given a fixed reference measure, each input measure is represented by its optimal transport map from the reference. These maps define Euclidean embeddings whose pairwise distances approximate the original Wasserstein distances. Thus, embedding $n$ measures requires only $n$ transport problems, rather than solving a separate problem for each pair. This principle has also been applied to graph comparison. \citet{kolouri2020wasserstein} represent graphs through distributions of node embeddings and construct linear Wasserstein embeddings with respect to a common reference distribution. Nguyen and Tsuda \citep{nguyen2023linear} develop linear GW and extend it to fused GW, incorporating both graph structures and node features. Their approach embeds graphs through barycentric projections of transport plans to a common reference graph.

Our work adopts the same reference-based principle but uses a different representation and geometry. Rather than comparing distributions over node embeddings or graph structures, we represent graphs through Gaussian graph signals and exploit the BW geometry of their covariance matrices. After aligning each graph to a common reference covariance, we map its covariance into the tangent space at the reference using the corresponding optimal transport map, which has a closed-form in BW geometry \citep{takatsu2010wasserstein,bhatia2019bures}. %

\paragraph{Graph kernels and embeddings.}
Graph kernels, such as the Weisfeiler--Lehman kernel \citep{shervashidze2011weisfeiler}, provide a standard approach to graph classification. However, kernels constructed from alignment-based distances are not necessarily positive semidefinite. In particular, the Gaussian kernel $\exp(-\gamma d^2)$ is positive semidefinite for every $\gamma>0$ when $d$ is a Hilbertian distance, a property that pairwise fGOT does not generally guarantee \citep{nguyen2021learning,nguyen2023linear}.

By mapping graphs into a common Euclidean space, linear fGOT directly induces positive-semidefinite kernels. In particular, both the linear kernel and the Gaussian kernel constructed from the squared Euclidean distances between the embeddings are positive semidefinite.

\section{Preliminaries}\label{sec:prelim}

This section introduces the notation and reviews the Bures--Wasserstein geometry used throughout the paper.

\paragraph{Notation.}
For a matrix $M$, $\|M\|_F$ denotes its Frobenius norm, $\|M\|_*$ its nuclear norm (the sum of its singular values), and $\tr(M)$ its trace. We use the inner product $\langle M,M'\rangle=\tr(M^\top M')$. Let $\one\in\R^N$ denote the all-ones vector, $\Orth=\{U\in\R^{N\times N}:U^\top U=I_N\}$ the orthogonal group, where $I_N$ is the $N\times N$ identity matrix, and $\Perm$ the set of $N\times N$ permutation matrices. We also define the Birkhoff polytope
$
\B=\{S\in\R^{N\times N}:S\ge0,\ S\one=\one,\ S^\top\one=\one\},
$
which consists of all doubly stochastic matrices. For a symmetric matrix $A$, $A\succeq0$ ($A\succ0$) indicates that it is positive semidefinite (definite), and $A^{1/2}$ denotes its positive semidefinite square root.

\subsection{Graphs, filters and Gaussian representations}\label{sec:prelim-graphs}

Let $\mathcal G$ be a weighted undirected graph on $N$ nodes, with adjacency matrix $A\in\R^{N\times N}$, degree matrix $D=\operatorname{diag}(A\one)$, and Laplacian $L=D-A$. The Laplacian is symmetric positive semidefinite and admits the eigendecomposition
\begin{equation}\label{eq:laplacian}
L=\sum_{k=1}^N\lambda_k u_ku_k^\top,\qquad
0=\lambda_1\le\lambda_2\le\dots\le\lambda_N,
\end{equation}
where $\{u_k\}_{k=1}^N$ is an orthonormal basis of $\R^N$. Since $L\one=0$, we choose $u_1=\one/\sqrt N$.

\begin{definition}[Spectral filter]\label{def:filter}
Let $g:[0,\infty)\to(0,\infty)$ be a positive function. The filtered Laplacian of $\mathcal G$ is defined as
\begin{equation}\label{eq:filter}
G=g(L)=\sum_{k=1}^Ng(\lambda_k)\,u_ku_k^\top.
\end{equation}
\end{definition}

Since $u_k^\top\one=0$ for $k\ge2$, only the first term in~\eqref{eq:filter} contributes to $G\one$, giving
\begin{equation}\label{eq:constant}
G\one=g(0)\one.
\end{equation}
Throughout the paper, we use the heat kernel $g(\lambda)=e^{-h\lambda}$ with bandwidth $h>0$. Thus, $G=e^{-hL}$ is symmetric positive definite, $G^2=e^{-2hL}$, and $G\one=\one$ by~\eqref{eq:constant}, since $g(0)=1$. Following \cite{petric2019got,maretic2022fgot}, we represent the graph by the zero-mean Gaussian distribution $\mathcal N(0,G^2)$.

\paragraph{Graph sizes.}
We assume that all graphs in a collection have the same number $N$ of nodes. Graphs of different sizes are padded with isolated nodes to the largest graph size, so that pairwise and linear fGOT compare graphs of the same padded size. Each added isolated node contributes a diagonal entry $g(0)=1$ to $G$.

\subsection{Bures--Wasserstein distance}\label{sec:prelim-bw}

For $A,B\in \mathbb{R}^{N\times N}$ and $A,B\succeq0$, the Bures--Wasserstein (BW) distance is defined as
\begin{equation}\label{eq:bw}
\BW^2(A,B)
=
\tr(A)+\tr(B)
-2\tr\bigl(A^{1/2}BA^{1/2}\bigr)^{1/2}.
\end{equation}
It coincides with the squared $2$-Wasserstein distance between the zero-mean Gaussian distributions $\mathcal N(0,A)$ and $\mathcal N(0,B)$ \citep{bhatia2019bures,takatsu2010wasserstein}. We recall the following three standard results.

\begin{lemma}[Procrustes representation, \cite{bhatia2019bures}]\label{lem:procrustes}
For any factorisations $A=M^\top M$ and $B=M'^\top M'$,
\[
\BW^2(A,B)=\min_{U\in\Orth}\|M-UM'\|_F^2.
\]
In particular,
\[
\BW^2(A,B)=\min_{U\in\Orth}\|A^{1/2}-B^{1/2}U\|_F^2.
\]
\end{lemma}

Thus, the BW distance is the minimum Frobenius distance between covariance factors over all orthogonal transformations.

\begin{lemma}[Orthogonal Procrustes, \cite{schonemann1966generalized}]\label{lem:vonneumann}
Let $M\in\R^{N\times N}$ have singular value decomposition $M=UDQ^\top$. Then
\[
\max_{W\in\Orth}\tr(W^\top M)=\|M\|_*,
\]
and the maximum is attained at $W=UQ^\top$.
\end{lemma}

The optimal orthogonal transformation can therefore be computed from a single SVD.

\begin{lemma}[Nuclear-norm representation]\label{lem:nuclear}
Let $A\succ0$ and $R=A^{1/2}$. For any $M\in\R^{N\times N}$,
\begin{equation}\label{eq:nuclear}
\BW^2(A,M^\top M)
=
\tr(A)+\|M\|_F^2-2\|MR\|_*.
\end{equation}
\end{lemma}

This identity follows from Lemmas~\ref{lem:procrustes} and~\ref{lem:vonneumann}, and is equivalent to the fidelity identity
$\tr(A^{1/2}BA^{1/2})^{1/2}=\|B^{1/2}A^{1/2}\|_*$
for $B=M^\top M$. It provides the nuclear-norm representation used to establish concavity of the alignment objective in Section~\ref{sec:fw}.

\subsection{Transport maps and tangent vectors}\label{sec:prelim-tangent}

Let $\Sig_0\succ0$ and $X\succeq0$, and write $R_0=\Sig_0^{1/2}$. The optimal transport map from $\mathcal N(0,\Sig_0)$ to $\mathcal N(0,X)$ is linear and given by the symmetric positive semidefinite matrix \citep{takatsu2010wasserstein,bhatia2019bures}
\begin{equation}\label{eq:map}
T=R_0^{-1}\bigl(R_0XR_0\bigr)^{1/2}R_0^{-1}.
\end{equation}
In particular, if $Z\sim\mathcal N(0,\Sig_0)$, then $TZ\sim\mathcal N(0,X)$ and
$\E\|TZ-Z\|^2=\BW^2(\Sig_0,X)$.

The Riemannian logarithm at $\Sig_0$ is represented by $T-I_N$. Its squared norm is measured by
$\|U\|_{\Sig_0}^2=\tr(U\Sig_0U^\top)$.
To represent this tangent vector in the ordinary Frobenius inner product, we define
\begin{equation}\label{eq:tangent}
v=(T-I_N)R_0,
\end{equation}
so that $\|v\|_F^2=\|T-I_N\|_{\Sig_0}^2$. Since $T\Sig_0T=X$ and
$\tr(T\Sig_0)=\tr(R_0XR_0)^{1/2}$, we obtain
\[
\begin{aligned}
\|v\|_F^2
&=\tr\bigl((T-I_N)\Sig_0(T-I_N)\bigr)=\tr(X)+\tr(\Sig_0)
-2\tr\bigl(R_0XR_0\bigr)^{1/2}=\BW^2(\Sig_0,X).
\end{aligned}
\]
Thus, the Euclidean norm of $v$ equals the geodesic distance from $\Sig_0$ to $X$.

More generally, for two covariances $X_i,X_j$ with corresponding transport maps $T_i,T_j$ and tangent vectors $v_i,v_j$, and for $Z\sim\mathcal N(0,\Sig_0)$, we have
\begin{equation}\label{eq:l2}
\begin{aligned}
\|v_i-v_j\|_F^2=\tr\bigl((T_i-T_j)\Sig_0(T_i-T_j)\bigr)=\E\|T_iZ-T_jZ\|^2.
\end{aligned}
\end{equation}
This identity shows that the Euclidean distance between tangent representations corresponds to the $L^2$ distance under the coupling induced by the common reference Gaussian. In general, it differs from the BW distance between $X_i$ and $X_j$, which optimizes over all couplings. The linear fGOT distance introduced in Section~\ref{sec:linear} is precisely this Euclidean distance between tangent representations.

\subsection{fGOT as an orbit distance}\label{sec:prelim-orbit}

The permutation group $\Perm$ acts on covariance matrices by
$X\mapsto P^\top XP$. The BW distance is invariant under simultaneous
permutation of its arguments. The \emph{orbit} of graph $i$ is the set of all relabellings of its covariance, i.e.,
$
\mathcal O_i=\{P^\top G_i^2P:\ P\in\Perm\}$. For a covariance $\Sig\succeq0$, we define its distance to this orbit as
\begin{equation}\label{eq:point-orbit}
\BW(\Sig,\mathcal O_i)
=\min_{Y\in\mathcal O_i}\BW(\Sig,Y)
=\min_{P\in\Perm}\BW\bigl(\Sig,P^\top G_i^2P\bigr).
\end{equation}
This is the distance from $\Sig$ to graph $i$ under the best node
relabeling. The minimum is attained because $\Perm$ is finite.
The fGOT distance~\eqref{eq:fgot-intro} is the distance
between two orbits, i.e.,
\[\dF(i,j)=\min_{X\in\mathcal O_i,\;Y\in\mathcal O_j}\BW(X,Y).\]
By invariance under simultaneous permutations, for any
$X\in\mathcal O_i$ we have
$
\dF(i,j)=\BW(X,\mathcal O_j)$. Consequently, the distance to an orbit is 1-Lipschitz with respect to
the fGOT distance (see its proof in Appendix~\ref{app:proofs}),
\begin{equation}\label{eq:lipschitz}
\bigl|\BW(\Sig_0,\mathcal O_i)
-\BW(\Sig_0,\mathcal O_j)\bigr|
\le\dF(i,j).
\end{equation}

\subsection{Alignment plans}\label{sec:prelim-plans}

An \emph{alignment plan} is a doubly stochastic matrix $S\in\B$, that is,
a non-negative matrix whose rows and columns each sum to one. Rows index
the nodes of the graph, and columns index those of the reference graph.
The aligned covariance is defined as
\begin{equation}\label{eq:aligned}
X=S^\top G^2S.
\end{equation}
When $S=P\in\Perm$ is a permutation matrix, $X$ is a relabelling of
$G^2$ and belongs to the orbit of the graph. Otherwise, $S$ represents
a soft alignment, which averages node assignments. By the
Birkhoff--von Neumann theorem \citep{burkard2012assignment}, the
vertices of $\B$ are the permutation matrices.

\section{Linear fGOT and linearization-error bounds}\label{sec:linear}

Proofs of all results in Sections~\ref{sec:linear}--\ref{sec:barycenter} are given in Appendix~\ref{app:proofs}. Throughout, we consider a collection of $n$ graphs with filtered Laplacians $G_1,\dots,G_n$, all on $N$ nodes.

\begin{definition}[Linear fGOT]\label{def:linear}
Fix a reference $\Sig_0\succ0$ and write $R_0=\Sig_0^{1/2}$. For each graph $i$, choose an alignment plan $S_i\in\B$ (a permutation in the main method), set $X_i=S_i^\top G_i^2S_i$, and let $T_i$ and $v_i$ be the transport map~\eqref{eq:map} and tangent vector~\eqref{eq:tangent} associated with $X_i$. The \emph{radius} of graph $i$ is
$a_i=\|v_i\|_F=\BW(\Sig_0,X_i)$,
and the \emph{linear fGOT distance} is
\[
\dlin(i,j)=\|v_i-v_j\|_F .
\]
\end{definition}

Pairwise fGOT requires $n(n-1)/2$ alignments, whereas linear fGOT requires only $n$ alignments to a common reference. We now quantify how far $\dlin$ is from $\dF$ through the \emph{linearization error}
\[
e_{ij}=\dlin(i,j)-\dF(i,j).
\]

\subsection{Permutation alignments}\label{sec:linear-perm}

We first consider permutation alignments, $S_i=P_i\in\Perm$, as returned by the Frank--Wolfe method in Section~\ref{sec:fw}. The aligned covariance $X_i=P_i^\top G_i^2P_i$ is a relabelling of $G_i^2$ and therefore belongs to the orbit $\mathcal O_i$. An alignment is \emph{optimal} if its radius $a_i$ equals the point-to-orbit distance $\BW(\Sig_0,\mathcal O_i)$ defined in~\eqref{eq:point-orbit}. Finding such an alignment is a quadratic-assignment-type problem. The following theorem therefore distinguishes guarantees that hold for arbitrary permutations from those that require optimal alignments.

\begin{theorem}[Sandwich inequality]\label{thm:sandwich}
Let $P_i,P_j$ be any permutations, and let
$X_i=P_i^\top G_i^2P_i$ and $X_j=P_j^\top G_j^2P_j$.
Then
\begin{equation}\label{eq:sandwich-lower}
\dF(i,j)\;\le\;\BW(X_i,X_j)\;\le\;\dlin(i,j)\;\le\;a_i+a_j .
\end{equation}
If, in addition, $P_i$ and $P_j$ are optimal alignments to the reference, that is,
$a_i=\BW(\Sig_0,\mathcal O_i)$ and
$a_j=\BW(\Sig_0,\mathcal O_j)$ in the sense of~\eqref{eq:point-orbit}, then
\begin{equation}\label{eq:sandwich-upper}
\dlin(i,j)\;\le\;\dF(i,j)+2\min(a_i,a_j).
\end{equation}
\end{theorem}

Under permutation alignments, linear fGOT \textit{does not underestimate} fGOT. In particular, since~\eqref{eq:sandwich-lower} holds for any permutations, both $\dlin(i,j)$ and $\BW(X_i,X_j)$ are certified upper bounds on $\dF(i,j)$, regardless of the quality of the individual alignments $P_i$ and $P_j$. %
Under optimal alignments,~\eqref{eq:sandwich-upper} further gives  
\[\dF(i,j)\in
\left[
\max\{0,\dlin(i,j)-2\min(a_i,a_j)\},
\ \BW(X_i,X_j)
\right].\]

\begin{corollary}[Averaged error]\label{cor:avg}
Under optimal alignments, with
$e_{ij}=\dlin(i,j)-\dF(i,j)\ge0$,
\[
\frac{2}{n(n-1)}\sum_{i<j}e_{ij}
\;\le\;
\frac2n\sum_i a_i
\;\le\;
2\Big(\frac1n\sum_i a_i^2\Big)^{1/2}.
\]
\end{corollary}

Corollary~\ref{cor:avg} motivates choosing a reference that minimizes the mean squared radius. For fixed aligned covariances, this minimizer is their (equally weighted) BW barycenter, which motivates the alternating reference-construction procedure in Section~\ref{sec:barycenter}.

\subsection{Doubly stochastic plans and the softness term}

Soft alignment plans are attractive because Sinkhorn iterations compute them efficiently on GPUs (Section~\ref{sec:sinkhorn}) and because they depend differentiably on the input, making them suitable as layers in end-to-end trainable models \citep{nguyen2023linear,peyre2016gromov}. However, unlike permutation alignments, soft alignments do not preserve the graph's covariance up to relabelling. Consequently, linear fGOT \textit{may underestimate} fGOT. We quantify this underestimation through the \emph{softness} of an alignment plan $S$ for a graph with filter $G$, defined as its distance to the nearest permutation after filtering:
\begin{equation}\label{eq:softness}
\delta(S)=\min_{P\in\Perm}\|G(S-P)\|_F .
\end{equation}
This quantity can be computed exactly by solving one linear-assignment problem, since
\[
\|G(S-P)\|_F^2
=
\|GS\|_F^2+\tr G^2-2\langle G^2S,P\rangle,
\]
and only the last term depends on $P$. The following proposition shows that the possible underestimation is bounded by the sum of the softness values of the two alignment plans.

\begin{proposition}[Lower bound under soft alignment]\label{prop:soft}
For doubly stochastic plans $S_i,S_j$,
\[
\dlin(i,j)\ge
\dF(i,j)-\delta(S_i)-\delta(S_j)
\qquad\text{and}\qquad
\dlin(i,j)\le a_i+a_j.
\]
\end{proposition}

\noindent
We next show that the softness is controlled by a simple spectral quantity.

\begin{theorem}[Upper bound on softness]\label{thm:softness}
For $S\in\B$, let
$V(S)=\tr G^2-\|GS\|_F^2$ and
$E=\sum_{k\ge2}g(\lambda_k)^2=\tr G^2-g(0)^2$.
Then
\begin{equation}\label{eq:vbound}
\begin{aligned}
\delta(S)^2
\le V(S)=\sum_{k\ge2}g(\lambda_k)^2
\bigl(1-\|S^\top u_k\|^2\bigr) \le \bigl(1-\sigma_{\min}(S)^2\bigr)E
\le E,
\end{aligned}
\end{equation}
where $\sigma_{\min}(S)$ is the smallest singular value of the plan $S$ and $0\leq \sigma_{\min}(S)\leq 1$. Moreover,
\[
\tr(S^\top G^2S)=\tr G^2-V(S),
\qquad
S^\top G^2S\,\one=g(0)^2\one.
\]
Finally, $V(P)=0$ for every permutation matrix $P$, and for the uniform plan $\one\one^\top/N$,
\[
V(\one\one^\top/N)
=
\delta(\one\one^\top/N)^2
=
E.
\]
Thus, the constant $E$ cannot be improved.
\end{theorem}

\begin{remark}[Spectral interpretation]\label{rem:softness}
Each eigenmode $u_k$ of the filtered graph carries energy $g(\lambda_k)^2$; small eigenvalues correspond to large-scale structure. A permutation preserves every mode, whereas a soft plan retains only the fraction $\|S^\top u_k\|^2\le1$ of the energy in mode $k$. For the heat kernel, $E\le(N-1)e^{-2h\lambda_2}$. Thus, the potential loss of spectral energy is small when $h\lambda_2$ is large, as occurs under strong smoothing or for graphs with a large spectral gap. Conversely, when $h\lambda_2$ is small, soft alignment can discard more spectral energy and blur structural differences, particularly in graphs with communities or bottlenecks.
\end{remark}

\section{Aligning a graph to the reference}\label{sec:fw}

This section describes how to compute the alignment plan $S_i$ in
Definition~\ref{def:linear}. We first derive an alignment objective
from the linearization-error bounds in Section~\ref{sec:linear}
(Section~\ref{sec:fw-objective}). We show that this objective is
concave over the Birkhoff polytope and attains its minimum at a
permutation matrix. We then develop a multi-start Frank--Wolfe
heuristic, whose iterations alternate between an orthogonal Procrustes
step and a linear-assignment step
(Section~\ref{sec:fw-algorithm}). Section~\ref{sec:fw-features}
extends the objective to incorporate node features, and
Section~\ref{sec:sinkhorn} discusses the limitations of
Sinkhorn-based soft alignment.

\subsection{A concave objective}\label{sec:fw-objective}

\paragraph{Motivation.}
The bounds in Section~\ref{sec:linear} suggest two quantities that
should be controlled when aligning a graph to the reference. Let
$e_{ij}=\dlin(i,j)-\dF(i,j)$, and let $S_i,S_j$ be arbitrary doubly
stochastic plans, with corresponding radii $a_i,a_j$ and softness
values $\delta_i=\delta(S_i)$ and $\delta_j=\delta(S_j)$.
If $e_{ij}\ge0$, then $\dF(i,j)\ge0$ and Proposition~\ref{prop:soft}
give
$e_{ij}\le\dlin(i,j)\le a_i+a_j$.
If $e_{ij}<0$, the same proposition gives
$-e_{ij}\le\delta_i+\delta_j$.
Consequently,
\begin{equation}\label{eq:err-split}
\begin{aligned}
|\dlin(i,j)-\dF(i,j)|
&\le
\max\bigl(a_i+a_j,\delta_i+\delta_j\bigr)\le (a_i+\delta_i)+(a_j+\delta_j).
\end{aligned}
\end{equation}
The final bound separates into one term for each graph, allowing
each graph to be aligned to the reference independently of the
other graphs. By Theorem~\ref{thm:softness}, $\delta_i\le\sqrt{V_i}$, where
$V_i=V(S_i)$. Using $x+y\le\sqrt{2}\sqrt{x^2+y^2}$, we obtain
\begin{equation}\label{eq:err-F}
a_i+\delta_i
\le a_i+\sqrt{V_i}
\le\sqrt{2}\sqrt{a_i^2+V_i}.
\end{equation}
Thus, the contribution of graph $i$ to the error bound is controlled
by $a_i^2+V_i$. We use this squared objective rather than
$a_i+\sqrt{V_i}$ because it admits a closed-form expression, reduces
to the usual fGOT alignment objective for permutation plans, and
defines a concave function on the Birkhoff polytope
(Theorem~\ref{thm:concave}). In particular, its global minimum over
the Birkhoff polytope is attained at a permutation matrix. The
multi-start Frank--Wolfe method in Section~\ref{sec:fw-algorithm}
is a practical heuristic for finding a good permutation but not
guaranteed to find the global minimum.
For a permutation plan, $\delta_i=V_i=0$, so underestimation cannot
occur. In this case,~\eqref{eq:err-split} reduces to
$0\le e_{ij}\le a_i+a_j$, as in Theorem~\ref{thm:sandwich}.

\begin{definition}[Alignment objective]\label{def:F}
Let $G$ be the filter of a graph, let $\Sig_0\succ0$ be the
reference, and write $R_0=\Sig_0^{1/2}$. For a doubly stochastic
plan $S\in\B$, define the radius of the aligned graph and its
softness term by
\[
a(S)=\BW\bigl(\Sig_0,S^\top G^2S\bigr),
\qquad
V(S)=\tr G^2-\|GS\|_F^2.
\]
The \emph{alignment objective} is
\begin{equation}\label{eq:F}
\begin{aligned}
F(S) =a^2(S)+V(S)=\BW^2\bigl(\Sig_0,S^\top G^2S\bigr)
  +\tr G^2-\|GS\|_F^2.
\end{aligned}
\end{equation}
The alignment plan of each graph in Definition~\ref{def:linear}
is obtained by minimizing $F$ over $\B$.
\end{definition}

\begin{remark}[$V$ penalizes the spectral energy loss]
For a permutation $P$, we have $V(P)=0$ and $
F(P)=\BW^2(\Sig_0,P^\top G^2P)$.
Thus, minimizing $F$ over permutations is exactly the fGOT
alignment problem between the graph and the reference. For a
non-permutation plan, the term $V(S)$ penalizes the spectral energy
lost through averaging. Without this term, a soft plan could reduce
the trace of the aligned covariance $\tr(S^\top G^2 S)$ through averaging, thereby lowering the BW distance without improving the underlying node correspondence.
\end{remark}

\begin{theorem}[Concave extension]\label{thm:concave}
For every $S\in\B$,
\[
F(S)=\tr\Sig_0+\tr G^2-2\|GSR_0\|_*.
\]
Hence, $F$ is concave on $\B$, and the following properties hold:
\begin{enumerate}[label=(\alph*),nosep]
\item
\[
\min_{S\in\B}F(S)
=
\min_{P\in\Perm}F(P)
=
\min_{P\in\Perm}
\BW^2(\Sig_0,P^\top G^2P).
\]

\item
For every soft plan
$S=\sum_k\theta_kP_k$, where
$\theta_k\ge0$ and $\sum_k\theta_k=1$,
\[
F(S)\ge\sum_k\theta_kF(P_k)
\ge\min_k F(P_k).
\]
In particular, at least one permutation in the support of $S$
has an objective value no larger than $F(S)$.
\end{enumerate}
\end{theorem}

The squared radius alone has the expression
\[
a^2(S)
=
\tr\Sig_0+\|GS\|_F^2-2\|GSR_0\|_*.
\]
It consists of a convex term and a concave term, and its minimum
over $\B$ can be strictly smaller than its minimum over
permutations. The additional term
$V(S)=\tr G^2-\|GS\|_F^2$ cancels the convex term exactly,
yielding the concave objective in Theorem~\ref{thm:concave}.

To optimize this objective, we use the variational
representation of the nuclear norm (Lemma~\ref{lem:vonneumann}).
It expresses the alignment problem through two simpler
subproblems: an orthogonal Procrustes problem and a linear
assignment problem.

\begin{proposition}[Variational form]\label{prop:variational}
For every $S\in\B$,
\[
F(S)=\min_{W\in\Orth}\Phi(W,S),
\qquad
\Phi(W,S)
=
\tr\Sig_0+\tr G^2-2\langle GWR_0,S\rangle.
\]
For fixed $S$, a minimizer is
$W=UQ^\top$, where
$GSR_0=UDQ^\top$ is a singular value decomposition.
This is an orthogonal Procrustes problem. For fixed $W$,
$\Phi(W,S)$ is linear in $S$, and its minimum over $\B$ is
attained at a permutation matrix and can be found by solving
a linear assignment problem.

For permutation plans $S=P\in\Perm$, minimizing $F(P)$ is
equivalent to
\begin{equation}\label{eq:wp}
\begin{aligned}
\min_{P\in\Perm}F(P)=
\min_{P\in\Perm}\min_{W\in\Orth}
\|R_0-W^\top GP\|_F^2=
\min_{P\in\Perm}\min_{W\in\Orth}
\|R_0-P^\top GW\|_F^2.
\end{aligned}
\end{equation}
This is a Wasserstein--Procrustes problem between the rows of
$G$, which represent node embeddings of the graph, and the rows
of $R_0$, which represent node embeddings of the reference.
\end{proposition}

\subsection{Frank--Wolfe alignment}\label{sec:fw-algorithm}

Frank--Wolfe, also known as the conditional gradient method
\citep{jaggi2013revisiting}, optimizes a function over a
polytope by repeatedly minimizing a linear approximation over
that polytope. For the concave objective $F$, the variational
form in Proposition~\ref{prop:variational} makes this linear
subproblem particularly simple. A supergradient of $F$ at $S$ is $
\nabla F(S)=-2GWR_0,
$ where $W$ is the Procrustes rotation from
Proposition~\ref{prop:variational}. The corresponding linear
subproblem is
\[
\min_{S'\in\B}\langle\nabla F(S),S'\rangle
=
-2\max_{\widetilde P\in\Perm}
\langle GWR_0,\widetilde P\rangle.
\]
Since the vertices of $\B$ are permutation matrices, this
subproblem is a linear assignment problem. It can be solved in
$O(N^3)$ time using a shortest-augmenting-path algorithm
\citep{burkard2012assignment}.

Because $F$ is concave, its restriction to the segment between
the current iterate and the assignment solution is also
concave. Its minimum along this segment is therefore attained
at one of the two endpoints. Thus, an exact line search over
Frank--Wolfe step sizes selects either a full step or no move.
Our algorithm starts from a permutation and retains only
permutation iterates: it accepts the assignment solution if
it strictly decreases $F$; otherwise it stops the
Frank--Wolfe iteration.

We also include an optional 2-swap search to escape some local
minima. For the current permutation $P$, consider all pairs
of distinct indices $k,l\in\{1,\ldots,N\}$. Let $Q_{kl}$ be
the permutation matrix obtained from the identity matrix
$I_N$ by interchanging its $k$-th and $l$-th columns. Each
candidate is $
P''=PQ_{kl}.$ We evaluate all $N(N-1)/2$ candidates and select the one
with the smallest objective value. It is accepted only if
it strictly decreases $F$; otherwise, the algorithm
terminates. Consequently, when the 2-swap option is enabled,
the final permutation admits no improving Frank--Wolfe
assignment step or pairwise exchange.

\begin{algorithm}[t]
\caption{Frank--Wolfe alignment of graph $G$ to reference $\Sig_0$, with an optional 2-swap search}
\label{alg:fw}
\begin{algorithmic}[1]
\Require $G$, $R_0=\Sig_0^{1/2}$; initial permutations:
previous plan (if available), heat-signature matching,
and $r$ random permutations; option $\textsc{swap}\in\{\text{on},\text{off}\}$
\For{each initial permutation $P$}
  \Repeat
    \State $UDQ^\top\gets\mathrm{svd}(GPR_0)$
    \State $W\gets UQ^\top$
    \Comment{Procrustes rotation}
    \State $P'\gets
    \argmax_{\widetilde P\in\Perm}
    \langle GWR_0,\widetilde P\rangle$
    \Comment{Linear assignment}
    \If{$F(P')<F(P)$}
      \State $P\gets P'$
      \Comment{Full step}
    \ElsIf{$\textsc{swap}=\text{on}$ and the best 2-swap $P''$ of $P$
    satisfies $F(P'')<F(P)$} \Comment{optional, $O(N^5)$}
      \State $P\gets P''$
    \Else
      \State \textbf{stop}
    \EndIf
  \Until{stop}
\EndFor
\State \Return the best $P$ over all initial permutations
\end{algorithmic}
\end{algorithm}

\begin{theorem}[Frank--Wolfe on the concave extension]\label{thm:fw}
Algorithm~\ref{alg:fw} has the following properties:
\begin{enumerate}[label=(\roman*),nosep]
\item $F$ is non-increasing along the iterates.
\item For each Frank--Wolfe direction, an exact line search over
step sizes $\gamma\in[0,1]$ selects either the full step
$\gamma=1$ or no move.
\item Every iterate is a permutation matrix, so $V=0$ and
$F=a^2$ throughout.
\item The algorithm terminates after finitely many accepted
updates. At termination, no assignment step and, when enabled,
no pairwise exchange strictly decreases the objective.
\end{enumerate}
\end{theorem}

\begin{remark}[What Frank--Wolfe does not guarantee]
Minimizing a concave function over $\B$ is NP-hard in general.
Thus, Algorithm~\ref{alg:fw} is a heuristic and does not
guarantee a global minimizer. The multi-start strategy helps
explore different local solutions but does not remove this
limitation. Nevertheless, any permutation returned by the
algorithm satisfies the sandwich bound in
Theorem~\ref{thm:sandwich}; a suboptimal alignment can make
the bound looser, but does not invalidate it. The algorithm is closely related to the alternating
Hungarian--Procrustes scheme for Wasserstein--Procrustes
\citep{grave2019unsupervised}. Theorems~\ref{thm:concave}
and~\ref{thm:fw} provide a variational interpretation of
this procedure as full-step Frank--Wolfe on a concave
extension of the permutation alignment objective
\citep{maron2018probably}.
\end{remark}

\paragraph{Computational cost and initialization.}
Each iteration requires an orthogonal Procrustes computation
and a linear assignment, both with $O(N^3)$ complexity.
Evaluating the objective at a candidate permutation also
requires computing a nuclear norm, which can be obtained
from an SVD; this does not change the $O(N^3)$ per-iteration
complexity. The optional 2-swap search considers
$O(N^2)$ candidates, each requiring an objective evaluation,
and therefore costs $O(N^5)$ per pass. It is practical for
small graphs, typically with $N\lesssim20$.

We initialize the search using heat-signature matching
\citep{sun2009concise} and random permutations. When the
reference is updated (Section~\ref{sec:barycenter}), the
alignment from the previous round is also used as an
initialization. Consequently, the objective value of the
selected alignment does not increase across reference-update
rounds (Appendix~\ref{app:details}).

\subsection{Node features}\label{sec:fw-features}

Node labels or attributes are collected in a feature matrix
$X\in\mathbb{R}^{N\times d}$, with zero rows assigned to
padded nodes. Following fused Gromov--Wasserstein
\citep{vayer2020fused,nguyen2023linear}, we incorporate
feature information into the alignment objective. Let $X_0$
denote the feature matrix of the reference. With a weight $\beta\ge0$ that controls the contribution of the features, we define the fused objective
\begin{equation}\label{eq:Fbeta}
\begin{aligned}
F_\beta(S)
={}&F(S)+\beta\bigl(
\|X_0\|_F^2+\|X\|_F^2
-2\langle S,XX_0^\top\rangle
\bigr).
\end{aligned}
\end{equation}
For a permutation $P$, the additional term is
$
\beta\|X_0-P^\top X\|_F^2,
$
the squared Frobenius distance between the reference features
and the aligned graph features. Since the feature term is
affine in $S$, $F_\beta$ remains concave on $\B$.
Consequently, Theorem~\ref{thm:concave}(a)--(b) and
Theorem~\ref{thm:fw} continue to hold with $F_\beta$ in
place of $F$.

The Frank--Wolfe algorithm changes only in its assignment
step, which becomes
\[
P'\gets
\argmax_{\widetilde P\in\Perm}
\left\langle
GWR_0+\beta XX_0^\top,\widetilde P
\right\rangle.
\]
The embedding of graph $i$ is augmented to
$
\bigl(v_i,\sqrt{\beta}\,P_i^\top X_i\bigr),$
where $X_i$ denotes its feature matrix. The resulting
squared distance is
\[
d_\beta^2(i,j)
=
\|v_i-v_j\|_F^2
+
\beta\|P_i^\top X_i-P_j^\top X_j\|_F^2.
\]
The feature term is the cost associated with the composed
relative permutation $P_iP_j^\top$, since
\[
\|P_i^\top X_i-P_j^\top X_j\|_F
=
\|X_i-P_iP_j^\top X_j\|_F.
\]
The first term retains the linear fGOT bounds of
Section~\ref{sec:linear}. The reference features $X_0$
are constructed together with $\Sig_0$
(Section~\ref{sec:barycenter}). Incorporating features
adds a matrix product $XX_0^\top$ of cost $O(N^2d)$
per assignment step.

\subsection{Sinkhorn alignment}\label{sec:sinkhorn}

Entropic regularization is a common approach to relaxing
alignment problems \citep{cuturi2013sinkhorn,peyre2016gromov}.
Entropic Gromov--Wasserstein alignment
\citep{peyre2016gromov} follows the same general
linearization strategy as Frank--Wolfe but replaces the
linear-assignment subproblem with an entropy-regularized
optimization problem. Specifically, each step solves
\begin{equation}\label{eq:entropic-step}
S^+
=
\argmin_{S'\in\B}
\left\{
\langle\nabla F(S),S'\rangle
-\varepsilon H(S')
\right\},
\qquad
H(S)=-\sum_{j,k}S_{jk}\log S_{jk},
\end{equation}
where $\varepsilon>0$ is the regularization temperature.
The solution can be computed by Sinkhorn iterations,
which alternately normalize rows and columns. We refer
to this procedure as \emph{entropic DCA}, since it
minimizes a linear upper bound of the concave term together
with the convex negative-entropy term. Algorithm~\ref{alg:sinkhorn}
(Appendix~\ref{app:sinkhorn}) additionally uses temperature
annealing and rounds the final soft plan to a permutation.

For a fixed temperature, the update in~\eqref{eq:entropic-step}
has the following properties.

\begin{theorem}[Entropic DCA]\label{thm:dca}
For a fixed temperature $\varepsilon>0$, the iterates
$S^{(t)}$ generated by~\eqref{eq:entropic-step} satisfy:
\begin{enumerate}[label=(\roman*),nosep]
\item $F-\varepsilon H$ is non-increasing along the iterates;
\item for all $t$,
$
F(S^{(t)})
\le F(S^{(0)})+\varepsilon N\log N;
$
\item every iterate lies in the interior of $\B$ and is
therefore not a permutation matrix.
\end{enumerate}
\end{theorem}

Theorems~\ref{thm:concave}--\ref{thm:dca} highlight
three limitations of Sinkhorn alignment for linear fGOT.
First, Sinkhorn decreases $F-\varepsilon H$, rather than
$F$, which is the objective appearing in the
linearization-error bound. Moreover,
Theorem~\ref{thm:concave}(b) guarantees that some
permutation in the support of a soft plan has an objective
value no larger than that of the soft plan itself.
However, this does not imply that rounding the plan will
find a globally optimal permutation.

Second, Sinkhorn returns soft plans, so the linearization-error
bounds include the additional softness terms. The loss of
spectral energy can also reduce the trace of the aligned
covariances and lead to reference shrinkage
(Proposition~\ref{prop:collapse}). Third, Sinkhorn introduces
a temperature parameter: a large $\varepsilon$ produces
softer plans, whereas a small $\varepsilon$ generally
requires more iterations to obtain an accurate solution
\citep{altschuler2017near}. In contrast, the Frank--Wolfe
linear-assignment subproblem is solved exactly.

Sinkhorn remains useful when alignment is embedded in an
end-to-end trainable model, since its output depends
differentiably on the input. For linear fGOT, however,
permutation alignments provide the sharper guarantees
established in Section~\ref{sec:linear}. We therefore use
the Frank--Wolfe method for the main algorithm.

\section{Reference construction}\label{sec:barycenter}

Linear fGOT is accurate when the graphs are close to the reference: by Corollary~\ref{cor:avg}, the averaged error is at most twice the root mean squared radius. This section builds references that make the radii small. Section~\ref{sec:bary-one} constructs one reference by alternating the alignment of Section~\ref{sec:fw} with a BW barycenter, which decreases the error bound at every step, and explains why the alignments must be permutations. Section~\ref{sec:bary-multi} extends the construction to multiple references.

\subsection{One reference: alternating alignment and barycenter}\label{sec:bary-one}

\paragraph{Objective.} For a reference $\Sig_0$ and plans $S_1,\dots,S_n$, let $F_i(S_i)=a_i^2+V_i$, with $a_i=a(S_i)$ and $V_i=V(S_i)$, be the alignment objective~\eqref{eq:F} of graph $i$, and let
\begin{equation}\label{eq:J}
J(\Sig_0,S_1,\dots,S_n)=\frac1n\sum_{i=1}^n F_i(S_i)=\frac1n\sum_{i=1}^n\bigl(a_i^2+V_i\bigr).
\end{equation}
For permutation alignments, $V_i=0$ and $J$ is the mean squared radius, so Corollary~\ref{cor:avg} bounds the averaged error by $2\sqrt J$. For soft plans, averaging~\eqref{eq:err-split}--\eqref{eq:err-F} over pairs and applying Jensen's inequality gives $2\sqrt2\sqrt J$. In both cases a small $J$ means a small error, so we choose the reference and the alignments together by minimizing $J$.

\paragraph{Algorithm.} $J$ has two blocks of variables, and each block is easy to optimize when the other is fixed. For a fixed reference, $J$ splits into $n$ independent alignment problems, which Algorithm~\ref{alg:fw} solves. For fixed permutations, $J$ is the mean squared BW distance from $\Sig_0$ to the aligned covariances $P_i^\top G_i^2P_i$, which is minimized by their BW barycenter
\begin{equation}\label{eq:bary}
\bar\Sig=\argmin_{\Sig\succeq0}\ \frac1n\sum_{i=1}^n\BW^2\bigl(\Sig,P_i^\top G_i^2P_i\bigr)
\end{equation}
\citep{haasler2024bures}. Throughout the paper, BW barycenters are equally weighted: every graph has weight $1/n$, and in Algorithm~\ref{alg:kmeans} every graph of a cluster has the same weight. Algorithm~\ref{alg:bcd} alternates the two steps. With node features (Section~\ref{sec:fw-features}), the reference step also replaces $X_0$ by the mean $\frac1n\sum_iP_i^\top X_i$ of the aligned features, which minimizes the feature part of the objective for fixed plans.

\begin{algorithm}[t]
\caption{Reference by alternating alignment and BW barycenter}\label{alg:bcd}
\begin{algorithmic}[1]
\Require graphs $G_1,\dots,G_n$; initial reference $\Sig_0$ (e.g.\ $G_1^2$); number of rounds $M$
\For{$m=1,\dots,M$}
  \State $P_i\gets$ Algorithm~\ref{alg:fw}$(G_i,\Sig_0)$ for all $i$, with the previous $P_i$ as an additional start when $m>1$ \Comment{alignment step}
  \State $\Sig_0\gets$ BW barycenter of $\{P_i^\top G_i^2P_i\}_{i=1}^n$, fixed-point iteration started at $\Sig_0$ \Comment{reference step}
\EndFor
\State final alignment step; \\
\Return $\Sig_0$, $P_i$ and $v_i=(T_i-I_N)\Sig_0^{1/2}$ for all $i$
\end{algorithmic}
\end{algorithm}

\begin{theorem}[Monotone reference construction]\label{thm:bcd}
Along Algorithm~\ref{alg:bcd}, $J$ never increases. If an update is accepted only when it strictly decreases $J$, ties retain the current plans, and the procedure is run until no block update decreases $J$, then it terminates after finitely many accepted alignment updates.
\end{theorem}

The alignment step cannot increase $J$ because the previous permutation is included among the starts. For a fixed reference, only finitely many collections of permutations are possible; with strict-decrease acceptance and tie retention, no configuration can recur after a decrease. The reference update is the BW barycenter for the current plans and therefore minimizes the reference block.

Proposition~\ref{prop:collapse} provides a theoretical explanation for why soft alignment can damage the reference covariance, rather than merely observing that soft plans lose information. It supports our choice of permutation-valued alignment when constructing the reference.

\begin{proposition}[Soft plans shrink the barycenter]\label{prop:collapse}
Let $X_i=S_i^\top G_i^2S_i$ with $S_i\in\B$, $i=1,\dots,n$, where $g(0)=1$ and at least one $X_i$ is positive definite, and let $\bar\Sig$ be their equally weighted BW barycenter, as in~\eqref{eq:bary} with $X_i$ in place of $P_i^\top G_i^2P_i$. Then
\[
\tr\bar\Sig\le\Big(\frac1n\sum_{i=1}^n\sqrt{\tr G_i^2-V_i}\Big)^2,\qquad
\lambda_{\min}(\bar\Sig)\le\frac{1}{N-1}\Big[\Big(\frac1n\sum_{i=1}^n\sqrt{\tr G_i^2-V_i}\Big)^2-1\Big].
\]
\end{proposition}

\begin{remark}[Permutations avoid shrinking the barycenter]
    A soft plan discards the energy $V_i$ of graph $i$ (Theorem~\ref{thm:softness}), and the barycenter cannot hold more energy than the aligned graphs hold on average. For uniform plans, $V_i=E_i=\tr G_i^2-1$, the bounds become $1$ and $0$, and the reference collapses to the rank-one matrix $\one\one^\top/N$. A nearly singular reference can make the linearization poor because the tangent map~\eqref{eq:tangent} needs $R_0^{-1}$. In Algorithm~\ref{alg:bcd} the effect compounds from round to round, and $J$ is no longer guaranteed to decrease. Permutations avoid all of this, since $V_i=0$.
\end{remark}

\subsection{Multiple references}\label{sec:bary-multi}

A single reference must represent all graphs, so graphs that are
far from it have large radii and consequently looser
linearization-error bounds. To address this limitation, we
introduce $K$ references,
$\Sig^{(1)},\dots,\Sig^{(K)}$. Each graph is aligned
independently to every reference, yielding tangent vectors
$v_i^{(k)}$ and corresponding radii $a_{ik}$. We compare
two graphs using the reference that gives the smallest
Euclidean distance between their tangent representations:
\[
\dmin(i,j)
=
\min_{k=1,\dots,K}
\|v_i^{(k)}-v_j^{(k)}\|_F .
\]

\begin{theorem}[Multi-reference bound]\label{thm:multi}
For arbitrary permutation alignments,
\[
\dmin(i,j)\ge\dF(i,j).
\]
If all alignments are optimal with respect to their
corresponding references, define the covering radius $
\rho=\max_i\min_{k=1,\dots,K}a_{ik}. $
Then, $
\dF(i,j)\le\dmin(i,j)
\le\dF(i,j)+2\rho. $
\end{theorem}

Theorem~\ref{thm:multi} motivates choosing references that
cover the collection of graphs with a small radius $\rho$,
which corresponds to a $k$-center problem. Alternatively,
the averaged bound in Corollary~\ref{cor:avg} motivates
minimizing the mean squared distance to the nearest
reference,
\[
J_K=\frac1n\sum_{i=1}^n\min_{k=1,\dots,K}a_{ik}^2,
\]
which corresponds to a $k$-means problem on graphs modulo
node relabelling.

We initialize the $K$ references using farthest-first
traversal \citep{gonzalez1985clustering}, which achieves a
2-approximation to the optimal covering radius when the
candidate centers are restricted to the input graphs.
Starting from these references, we perform a Lloyd-type
alternation (Algorithm~\ref{alg:kmeans}, Appendix~\ref{app:sinkhorn}).
In each iteration, we align every graph to every reference,
assign each graph to its nearest reference, and update each
reference to the BW barycenter of the aligned covariances
in its cluster.

\begin{proposition}[Monotonicity and finite termination]
\label{prop:kmeans}
Along Algorithm~\ref{alg:kmeans}, the objective $J_K$ is
non-increasing. If ties in the nearest-reference assignment
retain the current labels and updates are accepted only
when they strictly decrease $J_K$, the algorithm terminates
after finitely many accepted updates.
\end{proposition}

\paragraph{Computational cost.}
Let $s$ denote the number of initialization starts and
$\bar t$ the average number of Frank--Wolfe steps per start.
With the 2-swap search off ($\textsc{swap}=\text{off}$ in
Algorithm~\ref{alg:fw}), one round of Algorithm~\ref{alg:bcd} requires
$O(n s\bar t N^3)$ time for graph alignments, in addition
to $O(n N^3)$ per iteration of the BW barycenter fixed-point
procedure. With the 2-swap search on, every swap pass adds
$O(N^5)$, and the alignment cost becomes
$O\bigl(ns(\bar tN^3+\bar qN^5)\bigr)$, where $\bar q$ is the
average number of swap passes per start. We therefore use the
2-swap search only for small graphs ($N\le20$ in
Section~\ref{sec:exp-synthetic}); all real-world experiments
use Frank--Wolfe without swaps, so that their cost is $O(N^3)$
per alignment step. In comparison, computing all pairwise fGOT
alignments requires $O(n^2s\bar t N^3)$ time. Algorithm~\ref{alg:kmeans}
requires $K$ alignments per graph and therefore multiplies
the alignment cost by $K$.

\section{Experiments}\label{sec:experiments}

We evaluate linear fGOT on synthetic graphs, where exact fGOT is available for small graphs (Section~\ref{sec:exp-synthetic}), and on five benchmark datasets (Section~\ref{sec:exp-real-world}). Implementation details and additional experiments are in Appendix~\ref{app:exp}.

\label{sec:setup}
\paragraph{Setup.} We use the heat kernel $g(\lambda)=e^{-h\lambda}$, with $h=0.8$ on synthetic graphs and $h$ selected on validation data otherwise. We compare \textbf{FW} and \textbf{FW + swap} (Algorithm~\ref{alg:fw} without and with 2-swaps; \emph{warm} adds the previous plan as a start in the barycenter loop, \emph{cold} does not), \textbf{Sinkhorn} (entropic DCA, Section~\ref{sec:sinkhorn}) at a fixed or annealed temperature, \textbf{+ round} (the nearest permutation of a soft plan), and, for $N=7$, \textbf{exact} alignment by enumeration (Appendix~\ref{app:details}).

\paragraph{Error measures.} Let $d^\circ$ be the target distance: exact fGOT $\dF$ for $N=7$, and otherwise pairwise fGOT $d_{\rm pair}$, computed for each pair by multi-start Frank--Wolfe, which is an upper bound on fGOT. Over the set $\mathcal I$ of all pairs $i<j$, we report
\[
\text{error}=\frac1{|\mathcal I|}\sum_{(i,j)\in\mathcal I}\bigl|\dlin(i,j)-d^\circ(i,j)\bigr|,\qquad
\text{signed error}=\frac1{|\mathcal I|}\sum_{(i,j)\in\mathcal I}\bigl(\dlin(i,j)-d^\circ(i,j)\bigr),
\]
and the relative error $\sum_{\mathcal I}|\dlin-d^\circ|/\sum_{\mathcal I}d^\circ$. A negative signed error means that linear fGOT underestimates the target on average. The signed error equals the error exactly when $\dlin(i,j)\ge d^\circ(i,j)$ on every pair.

\subsection{Synthetic graphs}\label{sec:exp-synthetic}

We consider graphs with $N=7$ nodes from three families: Erd\H{o}s--R\'enyi graphs ($p=0.45$), two-block stochastic block models (3+4 nodes, $p_{\rm in}=0.9$, $p_{\rm out}=0.15$), and random trees with one additional edge. At this size, exact fGOT can be computed by enumerating all $7!=5040$ node permutations.

\paragraph{Single alignments.}\label{sec:exp-plan}
On 200 alignment problems with a known optimum (Appendix~\ref{app:plan}), FW + swap finds the exact optimum in 82.5\% of the problems (median relative gap 0, 2.2\,ms per graph). Soft plans never reach it, as Theorem~\ref{thm:concave}(b) predicts, and the best rounded Sinkhorn variant (annealed, 46\%) is 124 times slower.

\paragraph{Reference construction against exact fGOT.}\label{sec:exp-alt}
We run Algorithm~\ref{alg:bcd} for 10 rounds on 30 graphs (ten per family) with each alignment method, from the same initial reference, and compare linear fGOT with exact fGOT on all 435 pairs (Table~\ref{tab:alt} and Figure~\ref{fig:n7}, Appendix~\ref{app:plan}).
\begin{itemize}[nosep]
\item \emph{Permutation alignments are accurate and never underestimate.} With permutation alignments, the error (mean of $|\dlin-\dF|$ over the 435 pairs) is 0.022--0.044, whereas the exact distances $\dF$ average about 1, so linear fGOT is off by only 2--4\% of a typical distance. FW + swap (warm) has error 0.0260, almost that of exact alignment (0.0256). For these methods the signed error equals the error, so $\dlin\ge\dF$ on every pair, as Theorem~\ref{thm:sandwich} guarantees.
\item \emph{Soft plans underestimate and collapse the reference.} Sinkhorn at $\varepsilon=0.2$ and $0.05$ has errors 0.34 and 0.08, and its signed errors ($-0.34$ and $-0.08$) are almost minus the errors, so linear fGOT is below exact fGOT on almost every pair. These runs also drive $\lambda_{\min}(\Sig_0)$ to $10^{-12}$--$10^{-8}$, against at least $1.4\times10^{-3}$ with permutations (Propositions~\ref{prop:soft} and~\ref{prop:collapse}).
\item \emph{The bound objective behaves as predicted.} With warm permutation alignments, $J$ never increases (Theorem~\ref{thm:bcd}). The cold start, which drops the previous permutation from the starts, increases $J$ at some half-steps (by up to $1.2\times10^{-3}$). The warm start uses all the cold starts plus the previous permutation, so within a round it is never worse; the two runs still end at different values (final $J$ 0.1247 warm, 0.1225 cold) because their references differ after the first round. The bound $2\sqrt2\sqrt J$ is loose in value (about 1.0 for FW + swap), but it orders the eight methods as their errors do.
\end{itemize}
FW + swap (warm) takes 1.1\,s for 10 rounds, 83 times less than annealed Sinkhorn with rounding. The same pattern holds on 90 stochastic block models with $N=20$ (Appendix~\ref{app:sbm}).

\paragraph{Clustering.}\label{sec:exp-cluster}
Because linear fGOT embeds graphs in a Euclidean space, $k$-means applies directly. On 90 stochastic block models with $N=20$ in three classes (five draws; Appendix~\ref{app:cluster-sbm}), $k$-means on linear fGOT reaches ARI $0.69\pm0.14$, against $0.72\pm0.09$ ($k$-medoids) and $0.72\pm0.16$ (MDS + $k$-means) on pairwise fGOT, in a quarter of the time (6.1 against 24.2\,s). Pairwise fGOT is not Euclidean: 8.7\% of the eigenvalue mass of its MDS Gram matrix is negative, and its Gaussian kernel matrix is not positive semidefinite. The same holds on the real-world benchmarks, with 3.3--9.2\% negative mass without node features (Appendix~\ref{app:cluster-real}).

\paragraph{Scaling with the number of graphs.}\label{sec:exp-scaling}
On collections of 200 to 3200 stochastic block models ($N=20$, one CPU core), pairwise fGOT costs 6.5\,ms per pair: 133\,s for 200 graphs and, extrapolated, 9.3\,h for 3200. Linear fGOT, including the construction of the reference, takes 9.2\,s and 128\,s, speed-ups of 14 and about 260, and its time grows close to linearly (a factor 2.1--2.2 per doubling). A new graph is embedded in 2.4\,ms.

\subsection{Real-world datasets}\label{sec:exp-real-world}

\paragraph{Benchmarks and protocol.} We use five benchmark datasets \citep{kriege2020survey}: MUTAG, PTC-MR, PROTEINS, PROTEINS-F (the PROTEINS graphs with their 29 continuous node attributes) and IMDB-BINARY. In PROTEINS and PROTEINS-F, we remove the 28 of 1113 graphs with more than 150 nodes; all graphs are padded with isolated nodes to the largest graph of the dataset. Every dataset is used without node features ($\beta=0$) and with them (Section~\ref{sec:fw-features}): WL-refined node labels for MUTAG, PTC-MR and PROTEINS, the continuous attributes for PROTEINS-F, and node degrees \citep{xu2018powerful} for IMDB-BINARY. Without features, PROTEINS-F coincides with PROTEINS. We classify with an SVM on the Gaussian kernel $\exp(-\gamma d^2/m^2)$, $m$ the median training distance, and report its accuracy under stratified 10-fold cross-validation, repeated three times (30 test folds). In each training fold, the parameters ($\gamma$ and $C$, and in Table~\ref{tab:bench} also $h\in\{0.1,0.3,0.8,1.5\}$ and $\beta\in\{0.1,0.3,1,3,10\}$) are chosen on a stratified 20\% validation split; the SVM is then retrained on the whole training fold and evaluated once on the test fold (Appendix~\ref{app:bench}).

\paragraph{Linear against pairwise fGOT.} On all five datasets, we also compute pairwise fGOT on all pairs, at the $(h,\beta)$ most often selected for linear fGOT, with the same Frank--Wolfe solver on the same machine (Table~\ref{tab:pair}).

\begin{table}[t]
\centering
\resizebox{\textwidth}{!}{%
\begin{tabular}{llrrrrrcccc}
\toprule
& & \multicolumn{3}{c}{time (s)} & \multicolumn{2}{c}{agreement} & \multicolumn{2}{c}{SVM accuracy (\%)} & \multicolumn{2}{c}{clustering acc.\ (\%)}\\
\cmidrule(lr){3-5}\cmidrule(lr){6-7}\cmidrule(lr){8-9}\cmidrule(lr){10-11}
dataset & features & pairwise & linear & speed-up & rel.\ error & Spearman & pairwise & linear & pairwise & linear\\
\midrule
MUTAG (188) & none & 21 & 1.3 & 17$\times$ & 4.4\% & 0.950 & $85.5\pm8.0$ & $84.6\pm9.2$ & 85.1 & 85.1\\
 & labels & 37 & 1.9 & 19$\times$ & 3.5\% & 0.988 & $84.6\pm7.7$ & $84.8\pm7.6$ & 76.1 & 73.9\\
PTC-MR (344) & none & 1014 & 39 & 26$\times$ & 2.6\% & 0.990 & $53.1\pm8.7$ & $57.8\pm5.5$ & 57.0 & 57.0\\
 & labels & 1062 & 47 & 22$\times$ & 4.7\% & 0.986 & $62.9\pm6.6$ & $59.4\pm6.4$ & 56.4 & 55.5\\
PROTEINS (1085) & none & 21765 & 272 & 80$\times$ & 1.2\% & 0.999 & $71.3\pm4.2$ & $70.9\pm5.0$ & 58.2 & 58.3\\
 & labels & 33900 & 345 & 98$\times$ & 3.2\% & 0.998 & $74.5\pm3.1$ & $74.6\pm3.5$ & 58.3 & 62.4\\
PROTEINS-F (1085) & attributes & 34\,600 & 314 & 110$\times$ & 2.8\% & 0.998 & $72.4\pm3.6$ & $74.7\pm3.3$ & 58.4 & 58.4\\
IMDB-BINARY (1000) & none & 17114 & 188 & 91$\times$ & 0.4\% & 0.9995 & $69.5\pm4.3$ & $70.0\pm3.9$ & 53.7 & 53.7\\
 & degrees & 23001 & 233 & 99$\times$ & 1.3\% & 0.997 & $72.4\pm4.1$ & $72.7\pm3.6$ & 53.9 & 53.9\\
\bottomrule
\end{tabular}}
\caption{Pairwise against linear fGOT (one reference) on whole datasets (number of graphs in brackets), at the $(h,\beta)$ chosen for linear fGOT (Appendix~\ref{app:bench}). Time: all distances, one process. Relative error: $\sum|\dlin-d_{\rm pair}|/\sum d_{\rm pair}$ over all pairs, where $d_{\rm pair}$ is the multi-start Frank--Wolfe approximation. SVM: mean $\pm$ SD over 30 test folds; in each training fold, $\gamma$ and $C$ are chosen on a 20\% validation split, the SVM is retrained on the whole training fold and tested once. Clustering: spectral clustering into as many groups as classes, best kernel width, mean over 10 seeds. PROTEINS-F without features is PROTEINS.} %
\label{tab:pair}
\end{table}

\textbf{Linear fGOT is 17--110 times faster than pairwise fGOT}, and the speed-up grows with the number of graphs, from 17--19 on the 188 graphs of MUTAG to 80--110 on the 1000--1085 graphs of PROTEINS, PROTEINS-F and IMDB-BINARY; pairwise fGOT on PROTEINS with labels takes 9.4 hours, linear fGOT under six minutes. \textbf{The distances agree closely}: Spearman correlations are 0.95--0.999 and relative errors 0.4--4.7\%. \textbf{Classification accuracy is preserved}: SVM accuracies differ by less than one standard deviation on every dataset; the largest differences, both on PTC-MR, are 4.7 points in favour of linear fGOT without features and 3.5 points in favour of pairwise fGOT with labels. \textbf{Clustering accuracies are also similar} (last two columns): both distances give 85.1\% on MUTAG without features, and they differ by at most 4.1 points on other datasets. %

\paragraph{Multi-references.} With $K=4$ references (Algorithm~\ref{alg:kmeans}, 3 rounds), the relative error decreases in eight of the nine rows of Table~\ref{tab:pair} (five datasets, with and without node features; for example, from 3.5 to 2.8\% on MUTAG with labels), at 2.4--3.5 times the cost of one reference, so linear fGOT remains 6--41 times faster than pairwise fGOT; the effect on accuracy is within the noise ($-2.0$ to $+1.8$ points; Appendix~\ref{app:bench}).

\paragraph{Choice of reference.} Replacing the learned barycenter by a fixed reference, a random Erd\H{o}s--R\'enyi graph or $\Sig_0=I_N$, degrades the approximation of fGOT on all five datasets (Appendix~\ref{app:ablation}): the Spearman correlation with pairwise fGOT drops from 0.986--0.998 to 0.900--0.987 and 0.542--0.967, and the mean squared radius grows 1.3--10.7 times. Classification is less sensitive: a random graph stays within 2.2 points, while $\Sig_0=I_N$ loses 1.9--5.7 points.

\section{Discussion and limitations}\label{sec:limitations}
Linear fGOT replaces the $n(n-1)/2$ alignments of pairwise fGOT by $n$ alignments to a reference, with certified bounds and an alternating reference-construction procedure whose objective is non-increasing; in our experiments it agrees with pairwise fGOT within 0.4--4.7\% in distance and within one standard deviation in classification, at 17--110 times lower cost on the benchmark datasets with full pairwise comparisons, and up to about 260 times on the larger synthetic collections. It has several limitations. The theory assumes graphs of equal size, and padding changes the distance relative to fGOT's formulation for different sizes; rectangular plans are a natural extension. Frank--Wolfe finds local optima, although the lower bound holds for any permutation, and the bounds can be loose numerically; the observed agreement in ranking methods is empirical rather than a general guarantee. Linear fGOT inherits the accuracy of fGOT rather than improving on it: with node features its accuracy remains below the strongest published results on several datasets. Finally, each Frank--Wolfe step costs a dense $O(N^3)$ SVD, so the method is practical for graphs of up to a few hundred nodes on one CPU; the $O(N^5)$ swap search is affordable only for $N\lesssim20$ (Table~\ref{tab:cost}).

\bibliographystyle{plainnat}
\bibliography{references}

\appendix

\section{Proofs}\label{app:proofs}

\begin{proof}[Proof of~\eqref{eq:lipschitz}]
Let $X\in\mathcal O_i$ attain $\BW(\Sig_0,\mathcal O_i)$ and let $Y\in\mathcal O_j$ attain $\BW(X,\mathcal O_j)=\dF(i,j)$. By the triangle inequality, $\BW(\Sig_0,\mathcal O_j)\le\BW(\Sig_0,Y)\le\BW(\Sig_0,X)+\BW(X,Y)=\BW(\Sig_0,\mathcal O_i)+\dF(i,j)$, and exchanging $i$ and $j$ gives~\eqref{eq:lipschitz}.
\end{proof}
\begin{proof}[Proof of Theorem~\ref{thm:sandwich}]
\emph{First inequality.} Since $X_i\in\mathcal O_i$ and $X_j\in\mathcal O_j$, Section~\ref{sec:prelim-orbit} gives
\[
\dF(i,j)=\min_{Y\in\mathcal O_j}\BW(X_i,Y)\le\BW(X_i,X_j).
\]
\emph{Second inequality.} Let $Z\sim\mathcal N(0,\Sig_0)$. Then $T_iZ\sim\mathcal N(0,X_i)$ and $T_jZ\sim\mathcal N(0,X_j)$, so the pair $(T_iZ,T_jZ)$ is a coupling of these two Gaussians. By~\eqref{eq:l2}, its cost is $\E\|T_iZ-T_jZ\|^2=\|v_i-v_j\|_F^2=\dlin(i,j)^2$. Since $\BW^2(X_i,X_j)$ is the smallest cost over all couplings, $\BW(X_i,X_j)\le\dlin(i,j)$.

\emph{Third inequality.} By the triangle inequality, $\dlin(i,j)=\|v_i-v_j\|_F\le\|v_i\|_F+\|v_j\|_F=a_i+a_j$.

\emph{Upper bound~\eqref{eq:sandwich-upper}.} If the alignments are optimal, then $a_i=\BW(\Sig_0,\mathcal O_i)$ and $a_j=\BW(\Sig_0,\mathcal O_j)$, so~\eqref{eq:lipschitz} gives $a_j\le a_i+\dF(i,j)$. Combined with the third inequality,
\[
\dlin(i,j)\le a_i+a_j\le 2a_i+\dF(i,j).
\]
Exchanging the roles of $i$ and $j$ gives $\dlin(i,j)\le2a_j+\dF(i,j)$, and taking the smaller of the two bounds yields~\eqref{eq:sandwich-upper}.
\end{proof}

\begin{proof}[Proof of Corollary~\ref{cor:avg}]
By~\eqref{eq:sandwich-upper}, $e_{ij}\le2\min(a_i,a_j)\le a_i+a_j$. Averaging over pairs, where each $i$ appears in $n-1$ pairs, and applying Jensen's inequality gives the claim.
\end{proof}

\begin{proof}[Proof of Proposition~\ref{prop:soft}]
Let $P_i$ attain $\delta(S_i)$ and set $Y_i=P_i^\top G_i^2P_i$, a point of the orbit $\mathcal O_i$. Since $X_i=(G_iS_i)^\top(G_iS_i)$ and $Y_i=(G_iP_i)^\top(G_iP_i)$, Lemma~\ref{lem:procrustes} with $U=I_N$ gives $\BW(X_i,Y_i)\le\|G_iS_i-G_iP_i\|_F=\delta(S_i)$, and likewise for $j$. The coupling argument in the proof of Theorem~\ref{thm:sandwich} does not use that the plans are permutations, so it still gives $\dlin(i,j)\ge\BW(X_i,X_j)$. By the triangle inequality and the first inequality of~\eqref{eq:sandwich-lower} applied to $Y_i,Y_j$,
\[
\BW(X_i,X_j)\ge\BW(Y_i,Y_j)-\delta(S_i)-\delta(S_j)\ge\dF(i,j)-\delta(S_i)-\delta(S_j).
\]
The upper bound is the triangle inequality, as in Theorem~\ref{thm:sandwich}.
\end{proof}

\begin{proof}[Proof of Theorem~\ref{thm:softness}]
Write $S=\sum_k\theta_kP_k$ (Birkhoff decomposition, with $\theta_k\ge0$ and $\sum_k\theta_k=1$). The minimum in~\eqref{eq:softness} is at most the $\theta$-weighted mean,
\[
\delta^2\le\sum_k\theta_k\|GP_k-GS\|_F^2=\sum_k\theta_k\|GP_k\|_F^2-\|GS\|_F^2=\tr G^2-\|GS\|_F^2,
\]
a variance identity that uses $\sum_k\theta_kGP_k=GS$ and $\|GP_k\|_F^2=\tr G^2$. Expanding $\|GS\|_F^2=\sum_kg(\lambda_k)^2\|S^\top u_k\|^2$ and using $S^\top u_1=u_1$ (because $S^\top\one=\one$) gives the spectral form. Since $\|S\|_2=1$, we have $\sigma_{\min}(S)^2\le\|S^\top u_k\|^2\le1$, which gives the next two inequalities. The trace identity is $\tr(S^\top G^2S)=\|GS\|_F^2$, and $S^\top G^2S\one=S^\top G^2\one=g(0)^2S^\top\one=g(0)^2\one$ by~\eqref{eq:constant}. For the uniform plan, $S^\top u_k=0$ for $k\ge2$, and $\|G(\one\one^\top/N-P)\|_F^2=g(0)^2+\tr G^2-2g(0)^2=E$ for every $P$.
\end{proof}

\begin{proof}[Proof of Theorem~\ref{thm:concave}]
Lemma~\ref{lem:nuclear} with $M=GS$ gives $a^2(S)=\tr\Sig_0+\|GS\|_F^2-2\|GSR_0\|_*$, and adding $V(S)=\tr G^2-\|GS\|_F^2$ cancels $\|GS\|_F^2$. The map $S\mapsto GSR_0$ is linear and $\|\cdot\|_*$ is a norm, so $S\mapsto-2\|GSR_0\|_*$ is concave. A concave function on a polytope attains its minimum at a vertex, and the vertices of $\B$ are the permutation matrices, which gives (a). Jensen's inequality for the concave function $F$ gives (b).
\end{proof}

\begin{proof}[Proof of Proposition~\ref{prop:variational}]
By Lemma~\ref{lem:vonneumann}, $\|GSR_0\|_*=\max_{W\in\Orth}\tr(W^\top GSR_0)$, attained at $W=UQ^\top$. Since $G$ and $R_0$ are symmetric, $\tr(W^\top GSR_0)=\tr(R_0W^\top GS)=\langle GWR_0,S\rangle$, which gives the variational form. For~\eqref{eq:wp}, expand $\|R_0-W^\top GP\|_F^2=\tr\Sig_0+\tr G^2-2\tr(R_0W^\top GP)$ and use the same identity; the second form follows by transposition.
\end{proof}

\begin{proof}[Proof of Theorem~\ref{thm:fw}]
(i) By concavity, $F(S')\le F(S)+\langle\nabla F(S),S'-S\rangle$ for all $S'\in\B$. The assignment step minimizes the right-hand side over $\B$, and the right-hand side equals $F(S)$ at $S'=S$; hence $F(P')\le F(S)$. Accepted swaps decrease $F$ strictly. (ii) On the segment $S+\gamma(P'-S)$, $F$ is concave in $\gamma$ and therefore attains its minimum over $[0,1]$ at an endpoint. (iii) All starts are permutations, and the linear subproblem returns a vertex of $\B$. (iv) There are finitely many permutations, and every accepted move strictly decreases $F$.
\end{proof}

\begin{proof}[Proof of Theorem~\ref{thm:dca}]
(i) By concavity of $F$, $F(S')-\varepsilon H(S')\le F(S)+\langle\nabla F(S),S'-S\rangle-\varepsilon H(S')$ for all $S'\in\B$. The step~\eqref{eq:entropic-step} minimizes the right-hand side over $\B$, and the right-hand side equals $F(S)-\varepsilon H(S)$ at $S'=S$; hence $F(S^+)-\varepsilon H(S^+)\le F(S)-\varepsilon H(S)$. (ii) Each row of a plan is a probability vector, so $0\le H\le N\log N$, and (i) gives $F(S^{(t)})\le F(S^{(0)})-\varepsilon H(S^{(0)})+\varepsilon H(S^{(t)})\le F(S^{(0)})+\varepsilon N\log N$. (iii) For $\varepsilon>0$, every entry of $S^+$ is positive.
\end{proof}

\begin{proof}[Proof of Theorem~\ref{thm:bcd}]
\emph{Alignment step.} Since the previous plan is among the starts of Algorithm~\ref{alg:fw}, Theorem~\ref{thm:fw}(i) implies that no $F_i$ increases. Without the warm start, the best of fresh starts may be worse than the previous plan, and monotonicity can fail.

\emph{Reference step.} The terms $V_i$ do not depend on $\Sig_0$, so minimizing $J$ over $\Sig_0$ amounts to minimizing $\sum_ia_i^2$, whose unique minimizer is the BW barycenter of the aligned covariances \citep{haasler2024bures}; uniqueness holds because the aligned covariances $P_i^\top G_i^2P_i$ are positive definite.

\emph{Termination.} All plans are permutations by Theorem~\ref{thm:fw} (iii), so they take finitely many values, and $J$ is non-increasing. With a tolerance on strict decrease, the procedure therefore stops after finitely many rounds.
\end{proof}

\begin{proof}[Proof of Proposition~\ref{prop:collapse}]
The barycenter is unique and satisfies the fixed-point equation $\bar\Sig=\frac1n\sum_i(\bar\Sig^{1/2}X_i\bar\Sig^{1/2})^{1/2}$ \citep{haasler2024bures}. Taking traces and applying H\"older's inequality for Schatten norms,
\[
\tr(\bar\Sig^{1/2}X_i\bar\Sig^{1/2})^{1/2}=\|X_i^{1/2}\bar\Sig^{1/2}\|_*\le\|X_i^{1/2}\|_F\,\|\bar\Sig^{1/2}\|_F=\sqrt{\tr X_i}\,\sqrt{\tr\bar\Sig}.
\]
Hence $\sqrt{\tr\bar\Sig}\le\frac1n\sum_i\sqrt{\tr X_i}$, and $\tr X_i=\tr G_i^2-V_i$ by Theorem~\ref{thm:softness}, which gives the first bound. By the same theorem, every $X_i$ has the eigenpair $(\one/\sqrt N,1)$. The fixed-point map preserves this eigenpair, so by uniqueness $\bar\Sig$ has it too. The remaining $N-1$ eigenvalues of $\bar\Sig$ therefore sum to $\tr\bar\Sig-1$, and the smallest is at most their mean, which gives the second bound.
\end{proof}

\begin{proof}[Proof of Theorem~\ref{thm:multi}]
Each term of the minimum satisfies the lower half of Theorem~\ref{thm:sandwich}, and hence so does the minimum. For the upper bound, choose $k$ with $a_{ik}\le\rho$. Theorem~\ref{thm:sandwich} at reference $k$ gives $\|v_i^{(k)}-v_j^{(k)}\|_F\le\dF(i,j)+2\min(a_{ik},a_{jk})\le\dF(i,j)+2\rho$, and $\dmin(i,j)$ is at most this term.
\end{proof}

\begin{proof}[Proof of Proposition~\ref{prop:kmeans}]
The alignment step does not increase any $a_{ik}$, by the warm starts and Theorem~\ref{thm:fw}(i). The assignment step minimizes $J_K$ over the labels $c$. The barycenter step minimizes, for each cluster, the sum of squared radii with the plans and labels fixed. Plans and labels take finitely many values, so the algorithm terminates.
\end{proof}

\section{Further algorithms}\label{app:sinkhorn}

\begin{algorithm}[h]
\caption{Sinkhorn (entropic DCA) alignment of graph $G$ to reference $\Sig_0$}\label{alg:sinkhorn}
\begin{algorithmic}[1]
\Require $G$, $R_0=\Sig_0^{1/2}$; temperatures $\varepsilon_1>\dots>\varepsilon_m>0$ (a single value if no annealing); outer rounds $M$; tolerance $\tau$
\State $S\gets\one\one^\top/N$ \Comment{uniform plan}
\For{$\varepsilon\in(\varepsilon_1,\dots,\varepsilon_m)$}
  \For{$\ell=1,\dots,M$}
    \State $UDQ^\top\gets\mathrm{svd}(GSR_0)$;\quad $C\gets-2\,GUQ^\top R_0$ \Comment{supergradient $\nabla F(S)$}
    \State $\alpha\gets0$, $\beta\gets0$ \Comment{dual potentials, $\alpha,\beta\in\R^N$}
    \Repeat \Comment{log-domain Sinkhorn}
      \State $\alpha_j\gets-\varepsilon\log\sum_k\exp\bigl((\beta_k-C_{jk})/\varepsilon\bigr)$ for all $j$ \Comment{rows sum to one}
      \State $\beta_k\gets-\varepsilon\log\sum_j\exp\bigl((\alpha_j-C_{jk})/\varepsilon\bigr)$ for all $k$ \Comment{columns sum to one}
    \Until{$\max_j\bigl|\sum_k\exp\bigl((\alpha_j+\beta_k-C_{jk})/\varepsilon\bigr)-1\bigr|<\tau$}
    \State $S_{jk}\gets\exp\bigl((\alpha_j+\beta_k-C_{jk})/\varepsilon\bigr)$ for all $j,k$ \Comment{solution of~\eqref{eq:entropic-step}}
  \EndFor
\EndFor
\State $P\gets\argmax_{\tilde P\in\Perm}\langle\tilde P,S\rangle$ \Comment{rounding: one linear assignment}
\State \Return soft plan $S$ and rounded permutation $P$
\end{algorithmic}
\end{algorithm}

\begin{algorithm}[h]
\caption{BW $k$-means references}\label{alg:kmeans}
\begin{algorithmic}[1]
\Require graphs $G_1,\dots,G_n$; number of references $K$; number of rounds $M$
\State initial references: $K$ graphs selected by farthest-first traversal (radii computed by Algorithm~\ref{alg:fw})
\For{$m=1,\dots,M$}
  \State align every graph to every reference by Algorithm~\ref{alg:fw}, warm-started per pair $(i,k)$, giving $X_i^{(k)}$ and $a_{ik}$
  \State assign graph $i$ to its nearest reference, $c(i)=\argmin_ka_{ik}$
  \State $\Sig^{(k)}\gets$ BW barycenter of $\{X_i^{(k)}:c(i)=k\}$ for each non-empty cluster $k$
\EndFor
\State final alignment of every graph to every reference \\
\Return references and tangent vectors $v_i^{(k)}$
\end{algorithmic}
\end{algorithm}

\section{Experimental details and additional experiments}\label{app:exp}

\subsection{Experimental details}\label{app:details}

\paragraph{Alignment methods.}
\begin{itemize}[nosep]
\item \textbf{FW} and \textbf{FW + swap}: Algorithm~\ref{alg:fw}, without and with the 2-swap search. Each alignment is run from the heat-signature matching described below and two random permutations; our implementation also runs Frank--Wolfe from the uniform plan $\one\one^\top/N$, whose first step returns a permutation. The best result is kept. Inside the barycenter loop, the plan from the previous round is added as a fourth start (\emph{warm}); the \emph{cold} variant omits it.
\item \textbf{Sinkhorn (entropic DCA)}: Algorithm~\ref{alg:sinkhorn} on $F$, with 20--30 outer steps at a fixed temperature $\varepsilon$ relative to the range of the first linearised cost. \emph{Annealed}: $\varepsilon$ from $0.3$ to $0.003$ geometrically over 8 stages of 10 steps, each warm-started from the previous plan.
\item \textbf{+ round}: nearest permutation $\argmax_{P\in\Perm}\langle P,S\rangle$, by one linear assignment.
\item \textbf{Exact}: enumeration of all $N!$ permutations, only for $N=7$.
\end{itemize}

\paragraph{Cost of an alignment.} Each Frank--Wolfe step costs one $N\times N$ SVD and one linear assignment, that is, $O(N^3)$. In our experiments, one to three steps suffice from a heat-signature start for $N\le30$, and about ten to twelve steps per start for $N$ between $80$ and $160$. The best-improvement 2-swap search evaluates all $N(N-1)/2$ exchanges, each by an SVD, and therefore costs $O(N^5)$ per pass; it is affordable for $N\lesssim20$.

\paragraph{Heat-signature start.} The heat-signature start matches nodes by their heat kernel signatures \citep{sun2009concise}, the diagonals of $e^{-tL}$ for $t\in\{0.25,0.5,1,2,4,8\}$ and solves one linear assignment on the squared distances between these node features. For the reference, the diagonals are computed from the pseudo-Laplacian $L_0=-\log(\Sig_0)/(2h)$; a barycenter is not in general of the form $e^{-2hL}$ for a graph Laplacian $L$, but $L_0$ suffices for an initial alignment. Inside the barycenter loop of Section~\ref{sec:barycenter}, the warm start (the plan from the previous round) is essential, because it guarantees that the alignment never gets worse from one round to the next.

\paragraph{Ground truth.} For $N=7$, fGOT~\eqref{eq:fgot-intro} is computed exactly by enumeration. For larger graphs, pairwise fGOT $d_{\rm pair}$ solves each pair $i<j$ by aligning graph $j$ to $\Sig_0=G_i^2$ with Algorithm~\ref{alg:fw}, from a heat-signature start and 4 random starts; these values are upper bounds on fGOT.

\paragraph{Classification protocol.} SVM on the kernel $\exp(-\gamma(d/\mathrm{median}\,d)^2)$, evaluated by 3 repeats of stratified 10-fold cross-validation, with $C\in\{0.1,1,10,100\}$, $\gamma\in\{0.25,0.5,1,2,4\}$ chosen by an inner 5-fold cross-validation on the training folds only. We report mean $\pm$ standard deviation over the 30 outer folds.

\subsection{Single alignments and reference construction on 7-node graphs}\label{app:plan}

We test the alignment step alone on 200 alignment problems, each consisting of one random 7-node graph and one fixed reference: in 100 problems the reference is the covariance of another graph, in the other 100 the BW barycenter of 8 graphs. Enumeration gives the exact optimum $F^\star=\min_{P\in\Perm}F(P)$. We report the fraction of problems in which a method attains $F^\star$ and the median relative gap $(F-F^\star)/F^\star$ (the median, because $F^\star\approx0$ in a few problems). Soft plans $S$ are scored by $F(S)=a^2(S)+V(S)$.

\begin{table}[h]
\centering
\small
\begin{tabular}{lrrrrr}
\toprule
& \multicolumn{2}{c}{exact optimum} & \multicolumn{2}{c}{median relative gap} & time\\
\cmidrule(lr){2-3}\cmidrule(lr){4-5}
alignment & soft & permutation & soft & permutation & per graph\\
\midrule
\textbf{FW + swap} & -- & \textbf{82.5\%} & -- & \textbf{0.000} & 2.2 ms\\
FW & -- & 23.5\% & -- & 0.129 & 0.4 ms\\
\midrule
Sinkhorn, $\varepsilon=0.3$ & 0\% & 40.0\% & 1.601 & 0.012 & 3.6 ms\\
Sinkhorn, $\varepsilon=0.03$ & 0\% & 34.5\% & 0.198 & 0.030 & 151.8 ms\\
Sinkhorn, $\varepsilon=0.003$ & 0\% & 21.0\% & 0.119 & 0.117 & 773.0 ms\\
annealed Sinkhorn & 0.5\% & 46.0\% & 0.011 & 0.004 & 273.0 ms\\
annealed Sinkhorn + round + FW & -- & 46.0\% & -- & 0.004 & 273.1 ms\\
\bottomrule
\end{tabular}
\caption{One alignment against the exact optimum (200 problems, $N=7$). ``Soft'': the plan returned by the method; ``permutation'': the plan of FW, or the rounded soft plan. The last Sinkhorn row uses the rounded annealed plan as the start of Algorithm~\ref{alg:fw}. Relative gap: $(F-F^\star)/F^\star$ for each problem, with $F^\star$ the exact optimum; we report its median over the 200 problems. Further temperatures are in Appendix~\ref{app:temp}.}
\label{tab:plan}
\end{table}

Table~\ref{tab:plan} gives the results. \textbf{FW + swap} finds the optimum in 82.5\% of problems with median relative gap 0, while FW alone (23.5\%) stops at first-order local minima. \textbf{Soft plans never reach the optimum} (0\% at every fixed temperature), as Theorem~\ref{thm:concave}(b) predicts. \textbf{Rounding} reduces their gap by one to two orders of magnitude, but a colder Sinkhorn is a worse one: the rounded plan is optimal in 40\% of problems at $\varepsilon=0.3$ and in 21\% at $\varepsilon=0.003$, while the time grows from 3.6 to 773 ms. Annealing gives the best Sinkhorn variant (46\%), still far below FW + swap and 124 times slower, and FW started from its rounded plan changed none of the 200 plans: the remaining gap is a combinatorial local minimum that only the swap search escapes.

\begin{figure}[h]
\centering
\includegraphics[width=\textwidth]{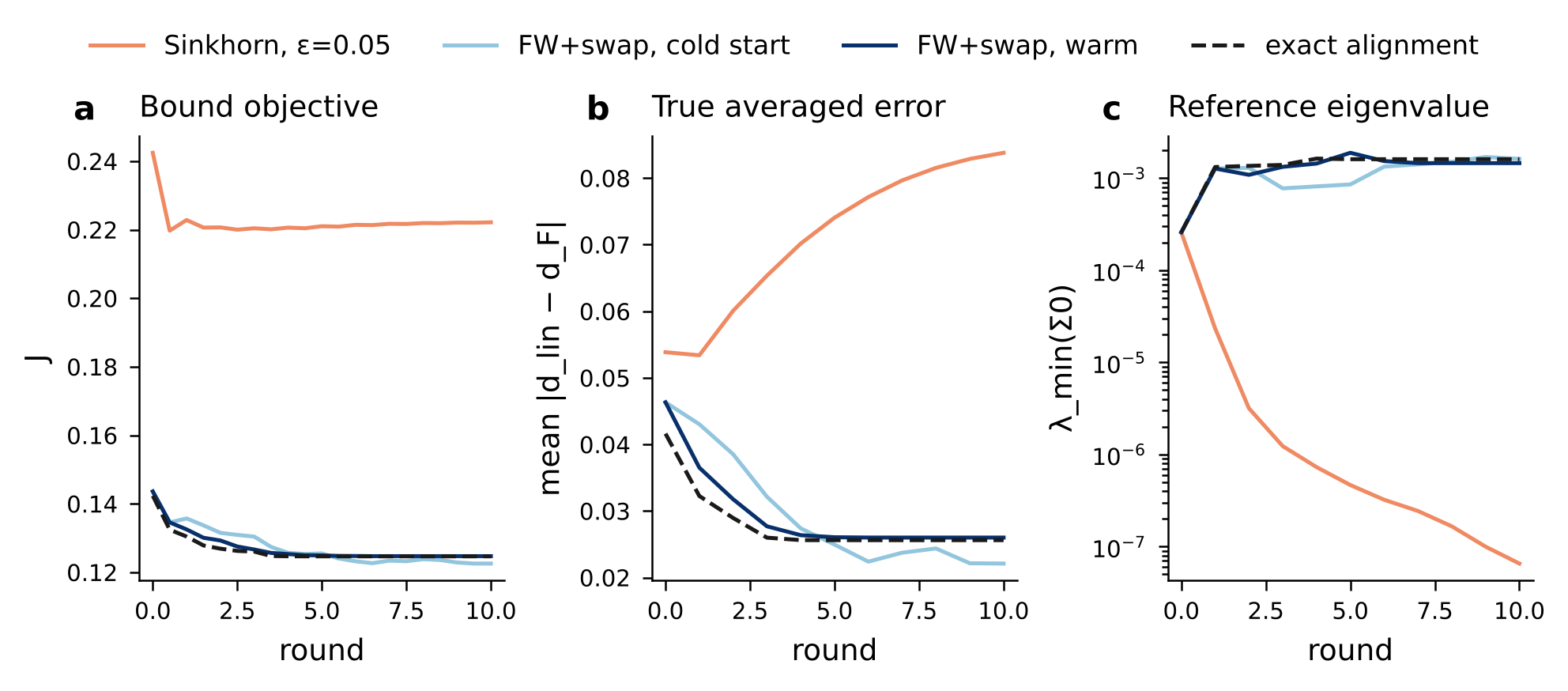}
\caption{Reference construction on 30 graphs with $N=7$. \textbf{(a)} The bound objective $J$ after every half-step. \textbf{(b)} True averaged error against exact fGOT. \textbf{(c)} Smallest eigenvalue of the reference: soft alignment collapses the reference.}
\label{fig:n7}
\end{figure}

Table~\ref{tab:alt} and Figure~\ref{fig:n7} give the reference construction of Section~\ref{sec:exp-alt}.

\begin{table}[h]
\centering
\small
\begin{tabular}{lccccccr}
\toprule
alignment step & final $J$ & max.\ increase of $J$ & $2\sqrt2\sqrt J$ & error & signed error & $\lambda_{\min}(\Sig_0)$ & time\\
\midrule
Sinkhorn $\varepsilon=0.2$, soft & 0.4587 & $+3.7\times10^{-2}$ & 1.916 & 0.3428 & $-0.3427$ & $1.4\times10^{-12}$ & 2.1 s\\
Sinkhorn $\varepsilon=0.05$, soft & 0.2222 & $+3.1\times10^{-3}$ & 1.333 & 0.0838 & $-0.0807$ & $6.5\times10^{-8}$ & 11.6 s\\
Sinkhorn $\varepsilon=0.01$, soft & 0.1438 & none & 1.073 & 0.0498 & $+0.0491$ & $6.1\times10^{-4}$ & 61.1 s\\
annealed Sinkhorn + round & 0.1285 & $+6.0\times10^{-3}$ & 1.014 & 0.0329 & $+0.0329$ & $1.4\times10^{-3}$ & 91.1 s\\
FW + swap, cold & 0.1225 & $+1.2\times10^{-3}$ & 0.990 & 0.0221 & $+0.0221$ & $1.6\times10^{-3}$ & 1.2 s\\
FW, warm & 0.1343 & none & 1.036 & 0.0442 & $+0.0442$ & $1.7\times10^{-3}$ & 0.4 s\\
\textbf{FW + swap, warm} & \textbf{0.1247} & \textbf{none} & 0.999 & \textbf{0.0260} & $+0.0260$ & $1.5\times10^{-3}$ & 1.1 s\\
exact alignment & 0.1246 & none & 0.999 & 0.0256 & $+0.0256$ & $1.6\times10^{-3}$ & 5.7 s\\
\bottomrule
\end{tabular}
\caption{Reference construction on 30 graphs with $N=7$. All methods start from the same initial reference (the covariance of one randomly chosen graph, $\lambda_{\min}=2.6\times10^{-4}$); each then runs Algorithm~\ref{alg:bcd} for 10 rounds with its own alignment step, so the final references differ (column $\lambda_{\min}(\Sig_0)$). ``Error'': mean of $|\dlin-\dF|$ over the 435 pairs; ``signed error'': mean of $\dlin-\dF$; ``none'': no increase beyond rounding ($\le6\times10^{-14}$). Time is for all 10 rounds.}
\label{tab:alt}
\end{table}

\subsection{Sinkhorn alignment and the temperature}\label{app:temp}\label{sec:exp-temp}

\begin{figure}[h]
\centering
\includegraphics[width=\textwidth]{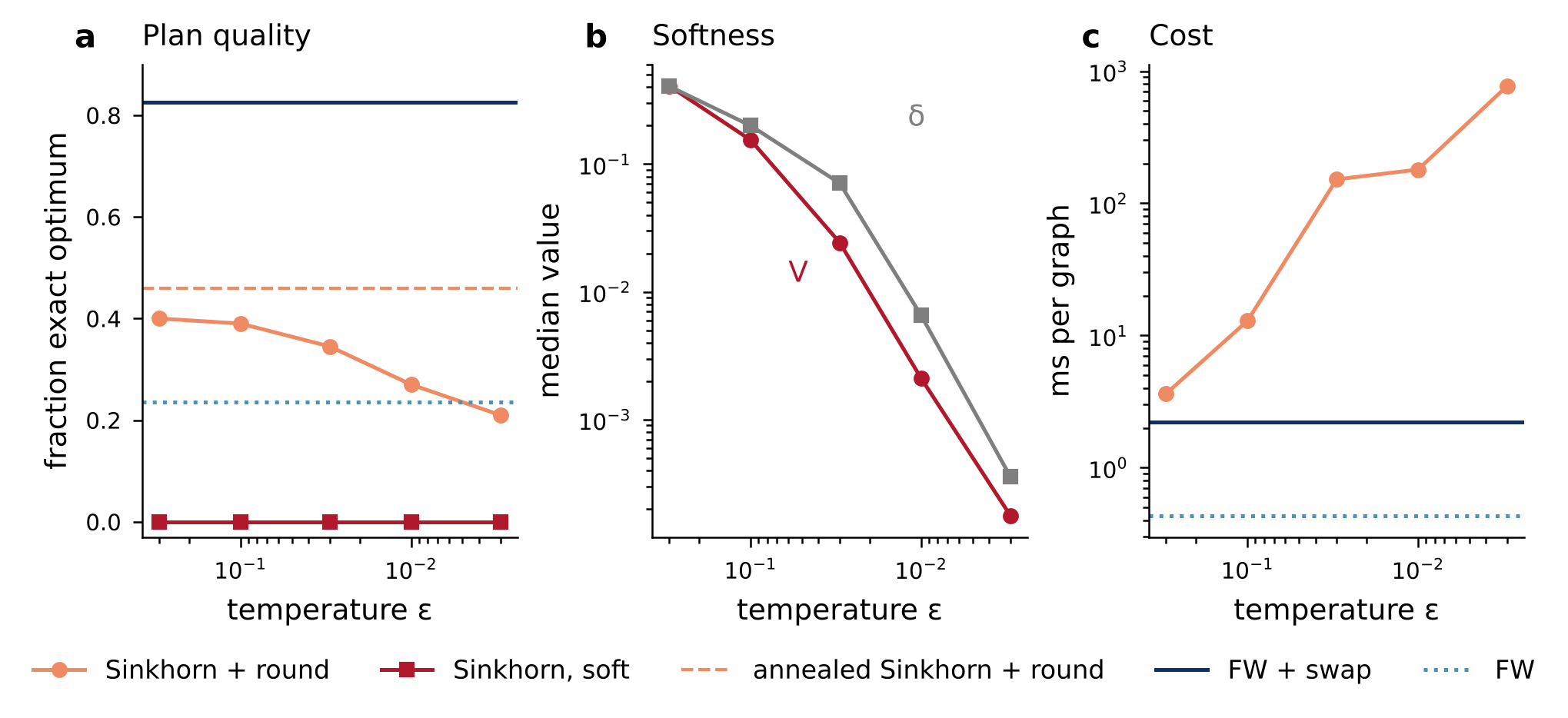}
\caption{Sinkhorn alignment as a function of the temperature (200 problems, $N=7$), from hot (left) to cold (right). \textbf{(a)} Fraction of problems where the plan reaches the exact optimum. Horizontal lines are methods with no single fixed temperature: FW and FW + swap, which need none, and annealed Sinkhorn with rounding, which sweeps $\varepsilon$ from $0.3$ to $0.003$. \textbf{(b)} Median softness $V$ (equal to the trace lost by the aligned covariance) and $\delta$. \textbf{(c)} Time per graph of one alignment.}
\label{fig:temp}
\end{figure}

Figure~\ref{fig:temp} shows the temperature dilemma of Section~\ref{sec:sinkhorn}. As $\varepsilon$ decreases from $0.3$ to $0.003$, the median softness falls from $V=0.41$ to $1.8\times10^{-4}$ ($\delta$ from $0.41$ to $3.6\times10^{-4}$) and the normalised entropy from $0.87$ to $0.001$; the time per alignment rises from 3.6 ms to 773 ms; and the quality of the rounded plan decreases. A cold Sinkhorn converges to the vertex nearest its start, like FW from a single start. The smallest gap of soft plans to the optimum over all pairs stays positive at every temperature (from $3.2\times10^{-2}$ at $\varepsilon=0.3$ to $3.9\times10^{-5}$ at $\varepsilon=0.003$). Polishing annealed, rounded plans with FW did not change them; the remaining gap is a combinatorial local optimum that only the swap search closes. %

\subsection{20-node stochastic block models}\label{app:sbm}\label{sec:exp-sbm}

We use 90 graphs with $N=20$ in 3 classes of 30: two blocks of 10 ($p_{\rm in}=0.60$, $p_{\rm out}=0.05$), two blocks of 10 ($0.45$, $0.15$), and four blocks of 5 ($0.80$, $0.08$). Pairwise fGOT is computed for each pair $i<j$ by aligning graph $j$ to $\Sig_0=G_i^2$ with FW + swap from 3 starts (Algorithm~\ref{alg:fw}).

\begin{table}[h]
\centering
\resizebox{\textwidth}{!}{%
\begin{tabular}{lccccccr}
\toprule
alignment step & final $J$ & max.\ increase & $2\sqrt2\sqrt J$ & error vs pairwise & $\lambda_{\min}(\Sig_0)$ & SVM accuracy & time\\
\midrule
Sinkhorn $\varepsilon=0.05$, soft & 0.2472 & $+1.6\times10^{-3}$ & 1.406 & 0.1055 & $1.5\times10^{-11}$ & $0.856\pm0.072$ & 35.5 s\\
FW + swap, cold & 0.1575 & $+4.4\times10^{-3}$ & 1.123 & 0.0453 & $2.3\times10^{-5}$ & $0.929\pm0.062$ & 72.7 s\\
FW, warm & 0.1497 & $<0$ & 1.094 & 0.0341 & $2.2\times10^{-5}$ & $0.958\pm0.039$ & 2.8 s\\
\textbf{FW + swap, warm} & \textbf{0.1430} & $<0$ & \textbf{1.070} & \textbf{0.0234} & $2.2\times10^{-5}$ & $0.902\pm0.059$ & 79.4 s\\
pairwise fGOT & -- & -- & -- & 0 & -- & $0.884\pm0.070$ & 397 s\\
\bottomrule
\end{tabular}}
\caption{90 SBM graphs with $N=20$. All methods start from the same initial reference and run Algorithm~\ref{alg:bcd} for 8 rounds with their own alignment step. ``$<0$'': $J$ decreased at every half-step. SVM: mean $\pm$ SD over 25 folds (5 repeats of 5-fold cross-validation).}
\label{tab:sbm}
\end{table}

\begin{figure}[h]
\centering
\includegraphics[width=\textwidth]{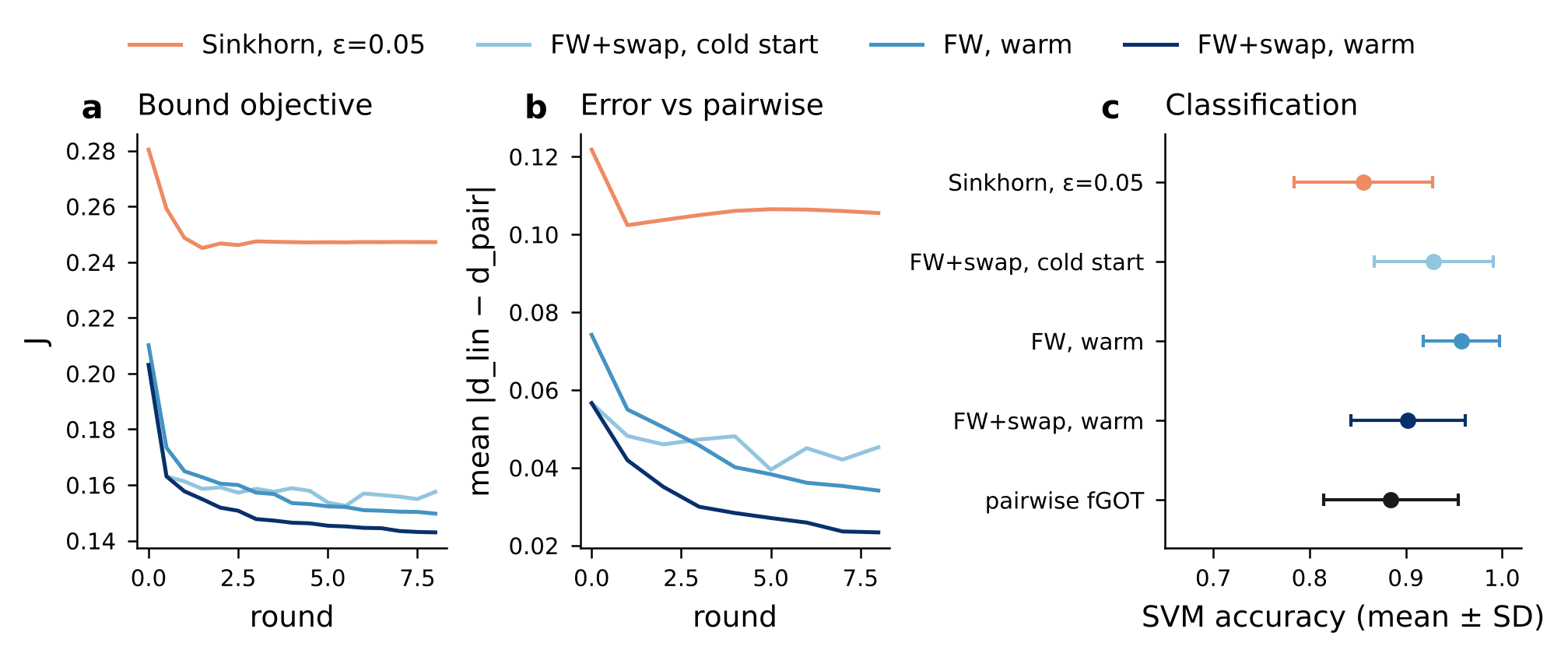}
\caption{90 SBM graphs with $N=20$. \textbf{(a)} Bound objective $J$ after every half-step. \textbf{(b)} Mean $|\dlin-d_{\rm pair}|$ over 4005 pairs. \textbf{(c)} SVM accuracy, mean $\pm$ SD over 25 folds.}
\label{fig:n20}
\end{figure}

Table~\ref{tab:sbm} and Figure~\ref{fig:n20} repeat the experiment of Section~\ref{sec:exp-alt} at $N=20$, where exact fGOT is out of reach, and add a classification task (SVM with $C=10$ and bandwidth equal to the median distance, 5 repeats of 5-fold cross-validation). The pattern of Section~\ref{sec:exp-alt} recurs: warm FW and FW + swap decrease $J$ at every half-step, whereas the cold start increases it (by up to $4.4\times10^{-3}$) and ends with a clearly higher $J$ (0.1575 against 0.1430) and error (0.0453 against 0.0234) than the warm start; FW + swap has the lowest $J$ and the lowest error against pairwise fGOT (0.0234), and the soft Sinkhorn run collapses again ($\lambda_{\min}=1.5\times10^{-11}$, error 0.11). Sorting the methods by $2\sqrt2\sqrt J$ again sorts them by error. The permutation methods (0.90--0.96) and pairwise fGOT ($0.88\pm0.07$) lie within about one standard deviation of each other in accuracy; only the soft Sinkhorn run is clearly below the permutation methods (0.856). FW (warm) is 142 times faster than pairwise fGOT. %

\subsection{Computational cost}\label{app:cost}\label{sec:exp-cost}

\begin{table}[h]
\centering
\small
\begin{tabular}{rrrr@{\hspace{2em}}rrr}
\toprule
\multicolumn{4}{c}{primitives (ms)} & \multicolumn{3}{c}{one alignment, 3 starts (ms)}\\
\cmidrule(r{2em}){1-4}\cmidrule{5-7}
$N$ & assignment & SVD & eigh & $N$ & FW & FW + swap\\
\midrule
20 & $<0.01$ & 0.11 & 0.05 & 10 & 0.8 & 7.0\\
50 & 0.04 & 0.60 & 0.33 & 20 & 1.7 & 147\\
100 & 0.30 & 2.31 & 0.95 & 40 & 16.8 & 2752\\
200 & 1.18 & 7.32 & 3.65 & 80 & 62 & --\\
500 & 9.12 & 60.1 & 21.2 & 160 & 481 & --\\
1000 & 49.3 & 371 & 106 & & &\\
\bottomrule
\end{tabular}
\caption{Left: cost of the primitives on random dense matrices. Right: one alignment of a two-block SBM graph ($p_{\rm in}=0.5$, $p_{\rm out}=0.1$) to the barycenter of 5 such graphs; FW needed 10.1 and 12.4 steps per start at $N=80$ and $160$. FW + swap was not run beyond $N=40$.}
\label{tab:cost}
\end{table}

Table~\ref{tab:cost} shows where the runtime goes. The linear assignment is not the bottleneck: for $N\ge100$ it is 6--8 times cheaper than the SVD that computes the Procrustes rotation. Since Frank--Wolfe needs only a few steps, each costing $O(N^3)$, one alignment costs $O(N^3)$ in practice. The 2-swap search costs $O(N^5)$ per pass and is affordable only for $N\lesssim20$. At $N=40$, the graphs are so dense that every method reaches $F\approx0$, so this row is reported only for its time.

Building the reference with Algorithm~\ref{alg:bcd} (FW, warm, 8 rounds, $N=20$) takes 2.6\,s for 90 graphs (1.6\,s for alignment and 1.1\,s for barycenters) and 7.3\,s for 300 graphs (4.3\,s and 3.0\,s). The cost therefore grows roughly linearly with the number of graphs. Frank--Wolfe needs about 3 steps per start in the first round and about 2.5 in later rounds, because the warm start is already close to a local optimum.

\subsection{Clustering of block models}\label{app:cluster-sbm}

We draw 5 independent datasets of 90 graphs with $N=20$ in 3 classes of 30: two blocks of 10 nodes ($p_{\rm in}=0.60$, $p_{\rm out}=0.05$), two blocks of 10 ($0.45$, $0.15$) and four blocks of 5 ($0.80$, $0.08$), and cluster each into 3 groups with the number of classes known and no tuning. Linear fGOT uses Algorithm~\ref{alg:bcd} (FW, warm, 8 rounds); pairwise fGOT solves each of the 4005 pairs by FW from the uniform plan, a heat-signature start and 4 random starts. Since $k$-means needs Euclidean vectors, pairwise fGOT is clustered by $k$-medoids, by $k$-means after classical multidimensional scaling (MDS), the standard embedding of a distance matrix, and by spectral clustering on the Gaussian kernel $\exp(-(d/\mathrm{median}\,d)^2)$. We report the adjusted Rand index (ARI) and normalised mutual information (NMI) against the true classes (Table~\ref{tab:cluster}). Spectral clustering with the untuned median bandwidth is the weakest choice for both distances.

\begin{table}[h]
\centering
\small
\begin{tabular}{llcc}
\toprule
distance & clustering & ARI & NMI\\
\midrule
linear fGOT & $k$-means on the embeddings $v_i$ & $0.69\pm0.14$ & $0.69\pm0.12$\\
linear fGOT & $k$-medoids & $0.64\pm0.08$ & $0.62\pm0.08$\\
linear fGOT & spectral (Gaussian kernel) & $0.53\pm0.14$ & $0.58\pm0.11$\\
\midrule
pairwise fGOT & $k$-medoids & $0.72\pm0.09$ & $0.70\pm0.09$\\
pairwise fGOT & classical MDS + $k$-means & $0.72\pm0.16$ & $0.71\pm0.14$\\
pairwise fGOT & spectral (Gaussian kernel) & $0.47\pm0.19$ & $0.56\pm0.14$\\
\midrule
\multicolumn{4}{l}{time for all distances: linear $6.1\pm0.2$\,s, pairwise $24.2\pm1.4$\,s}\\
\multicolumn{4}{l}{negative eigenvalue mass of the MDS Gram matrix: linear $0$, pairwise $8.7\%$}\\
\bottomrule
\end{tabular}
\caption{Clustering of 90 stochastic block models ($N=20$, 3 classes) into 3 groups, mean $\pm$ SD over 5 independently drawn datasets.}
\label{tab:cluster}
\end{table}

\subsection{Pairwise fGOT is not Euclidean on real data}\label{app:cluster-real}

A distance matrix is Euclidean exactly when the Gram matrix of classical multidimensional scaling (MDS) is positive semidefinite, and then the Gaussian kernel $\exp(-(d/\mathrm{median}\,d)^2)$ is positive semidefinite too. Table~\ref{tab:cluster-real} reports, for pairwise fGOT on the whole datasets at the configurations of Table~\ref{tab:pair}, the fraction of the absolute eigenvalue mass of the MDS Gram matrix that is negative, and the smallest eigenvalue of the Gaussian kernel matrix.

\begin{table}[h]
\centering
\small
\begin{tabular}{llcc}
\toprule
dataset & features & neg.\ MDS mass & $\lambda_{\min}$(kernel)\\
\midrule
MUTAG & none & 9.2\% & $-0.45$\\
 & labels & 0.15\% & $-0.004$\\
PTC-MR & none & 8.0\% & $-0.56$\\
 & labels & 5.9\% & $-0.19$\\
PROTEINS & none & 5.0\% & $-0.39$\\
 & labels & 0.007\% & $-0.002$\\
IMDB-BINARY & none & 3.3\% & $-0.82$\\
 & degrees & 0.68\% & $-0.045$\\
\bottomrule
\end{tabular}
\caption{Pairwise fGOT is not Euclidean, at the configurations of Table~\ref{tab:pair}. For linear fGOT, the negative MDS eigenvalue mass is below $2\times10^{-15}$ and the smallest Gaussian-kernel eigenvalue is above $-2\times10^{-14}$ in every row.}
\label{tab:cluster-real}
\end{table}

Pairwise fGOT is non-Euclidean in every row: strongly without node features (3.3--9.2\% negative MDS mass, smallest kernel eigenvalue down to $-0.82$), and weakly when a large feature weight makes the nearly Euclidean feature term dominate (0.007--0.15\% on PROTEINS and MUTAG with labels, $\beta=10$). Linear fGOT is exactly Euclidean in every row, up to rounding.

\subsection{Benchmark protocol and further results}\label{app:bench}

\paragraph{Node features.} For discrete node labels, labels are refined by two Weisfeiler--Lehman iterations \citep{shervashidze2011weisfeiler} (a node's new label encodes its label and the sorted labels of its neighbours, with dictionaries shared across the dataset); the indicator vectors of iterations 0, 1 and 2 are mapped to $\mathbb R^{128}$ by fixed Gaussian random projections and summed with weight $1/\sqrt3$, so that inner products of node features approximate the fraction of iterations at which two nodes share a label. The 29 continuous attributes of PROTEINS-F are standardised over all nodes of the dataset and divided by $\sqrt{29}$. For IMDB-BINARY the node degree is used as a discrete label. Rows of padded nodes are zero. Both encodings give rows of squared norm about one, which sets the scale of $\beta$.

\paragraph{Grids and selection.} Two runs are reported. Table~\ref{tab:pair} comes from a run on one desktop machine with the full grid $h\in\{0.1,0.3,0.8,1.5\}$ without features and $h\in\{0.1,0.3,0.8\}$, $\beta\in\{0.1,0.3,1,3,10\}$ with features (degrees on IMDB-BINARY: $h\in\{0.1,0.3\}$, $\beta\in\{0.3,1,3\}$); pairwise fGOT and linear fGOT with $K=4$ were then computed at the configuration that validation selected most often for linear fGOT. Table~\ref{tab:bench} comes from a run on a two-core server, where the most expensive configurations were skipped: without features, $h\in\{0.1,0.3,0.8,1.5\}$ (also $h=2$ on MUTAG and PTC-MR), $h\in\{0.3,0.8\}$ on PROTEINS and $h\in\{0.1,0.3,0.8\}$ on IMDB-BINARY; with labels or attributes, $h\in\{0.1,0.3,0.8\}\times\beta\in\{0.1,0.3,1,3\}$ and $\beta=10$ at $h=0.3$ (MUTAG, PTC-MR, PROTEINS); with degrees, $h\in\{0.1,0.3\}\times\beta\in\{0.3,1,3\}$. In both runs linear fGOT uses one reference, Algorithm~\ref{alg:bcd} with 4 rounds, and Frank--Wolfe from the warm start, the heat-signature start and 2 random permutations; the column ``+ features'' of Table~\ref{tab:bench} lets validation choose among all configurations with and without features. SVM on $\exp(-\gamma d^2/m^2)$, $m$ the median training distance, $\gamma\in\{0.25,0.5,1,2,4,8\}$, $C\in\{1,10,100,1000\}$. Outer stratified 10-fold cross-validation, repeated three times; in every training fold, $(h,\beta,\gamma,C)$ are chosen on a stratified 20\% validation split. Times in Table~\ref{tab:pair} are wall-clock times of one process.

\paragraph{Configurations of Table~\ref{tab:pair}.} The $(h,\beta)$ used in Table~\ref{tab:pair}, the values that validation chose most often for linear fGOT, are MUTAG $(0.1,0)$ and $(0.1,10)$, PTC-MR $(0.1,0)$ and $(0.1,0.3)$, PROTEINS $(0.1,0)$ and $(0.1,10)$, PROTEINS-F $(0.1,3)$ and IMDB-BINARY $(0.1,0)$ and $(0.1,0.3)$.

\paragraph{Multi-references.} Table~\ref{tab:pair-extra} gives linear fGOT with $K=4$ references at the configurations of Table~\ref{tab:pair}.

\begin{table}[h]
\centering
\small
\begin{tabular}{llrrrc}
\toprule
dataset & features & method & time (s) & rel.\ error & SVM accuracy\\
\midrule
MUTAG & none & linear, $K=4$ & 3.5 & 4.4\% & $86.2\pm8.2$\\
 & labels & linear, $K=4$ & 5.3 & 2.8\% & $84.2\pm7.8$\\
PTC-MR & none & linear, $K=4$ & 103 & 2.4\% & $59.6\pm6.4$\\
 & labels & linear, $K=4$ & 113 & 4.4\% & $59.5\pm5.7$\\
PROTEINS & none & linear, $K=4$ & 650 & 1.0\% & $70.1\pm5.2$\\
 & labels & linear, $K=4$ & 941 & 3.0\% & $74.6\pm3.8$\\
PROTEINS-F & attributes & linear, $K=4$ & 837 & 2.3\% & $72.7\pm2.7$\\
IMDB-BINARY & none & linear, $K=4$ & 660 & 0.4\% & $68.9\pm3.8$\\
 & degrees & linear, $K=4$ & 710 & 1.0\% & $72.4\pm4.1$\\
\bottomrule
\end{tabular}
\caption{Linear fGOT with $K=4$ references (BW $k$-means, 3 rounds, initialized by farthest-first traversal on the one-reference distances), at the configurations of Table~\ref{tab:pair}.}
\label{tab:pair-extra}
\end{table}

\subsection{Comparison with published results}\label{app:published}

Table~\ref{tab:bench} places linear fGOT among standard graph kernels and networks. With node features, it matches FGW with attributes on PROTEINS-F (74.7 against 74.6), and it is 3--4 points below the best published result on PROTEINS and IMDB-BINARY and 6--7 points below on MUTAG and PTC-MR. Linear fGOT is designed to approximate fGOT at low cost, not to replace learned or WL-based representations; its accuracy is that of fGOT, which Table~\ref{tab:pair} shows it reproduces.

\begin{table}[h]
\centering
\small
\begin{tabular}{lrcccccc}
\toprule
& & \multicolumn{2}{c}{linear fGOT (ours)} & \multicolumn{4}{c}{published} \\
\cmidrule(lr){3-4}\cmidrule(lr){5-8}
dataset & No. graphs & structure & + features (type) & WL & WWL & FGW & GIN \\
\midrule
MUTAG & 188 & $85.5\pm8.3$ & $84.1\pm7.7$ (labels) & 90.4 & 87.3 & 88.4 & 89.4 \\
PTC-MR & 344 & $57.6\pm7.1$ & $59.3\pm6.7$ (labels) & 59.9 & 66.3 & 65.3 & 64.6 \\
PROTEINS$^\dagger$ & 1113 & $70.4\pm4.7$ & $72.8\pm3.9$ (labels) & 75.0 & 74.3 & -- & 76.2 \\
PROTEINS-F$^{\dagger\ddagger}$ & 1113 & -- & $74.7\pm3.3$ (attributes) & -- & -- & 74.6$^a$ & -- \\
IMDB-B & 1000 & $70.8\pm4.3$ & $71.5\pm4.1$ (degrees) & 73.8 & 74.4$^a$ & 63.8$^s$ & 75.1 \\
\bottomrule
\end{tabular}
\caption{Classification accuracy (\%, SVM, mean $\pm$ SD over test folds, all hyperparameters chosen on validation splits inside the training folds). Published numbers: \citet{xu2018powerful} (WL subtree, GIN-0), \citet{togninalli2019wasserstein} (WWL) and \citet{vayer2020fused} (FGW); they use node labels (IMDB-B: node degrees); $^a$: with continuous attributes; $^s$: structure only. $^\dagger$: graphs with more than 150 nodes removed. $^\ddagger$: from the run of Table~\ref{tab:pair}; without features, PROTEINS-F is PROTEINS.}
\label{tab:bench}
\end{table}

\subsection{Choice of reference}\label{app:ablation}

We test whether the choice of reference matters by comparing three references, all at the configurations of Table~\ref{tab:pair} with node features:
\begin{itemize}[nosep]
\item \emph{Learned}: the BW barycenter built by Algorithm~\ref{alg:bcd}, as in Table~\ref{tab:pair}.
\item \emph{Random}: an Erd\H{o}s--R\'enyi graph on the padded size $N$, in which each of the $N(N-1)/2$ node pairs is joined independently with probability $p=\bar d/(N-1)$, where $\bar d$ is the mean degree of the real (non-padded) nodes of the dataset, so that the random graph has the same mean degree as the data. Its heat filter $G_{\rm ER}=e^{-hL_{\rm ER}}$ gives $\Sig_0=G_{\rm ER}^2$, and its node features $X_0$ are $N$ feature rows drawn at random from the real nodes of the dataset. On MUTAG, for example, $N=28$ and $\bar d\approx2.2$, so $p\approx0.08$ and the random graph has about 31 edges. We use three random seeds.
\item \emph{Trivial}: $\Sig_0=I_N$ and $X_0=0$, a reference that carries no information about the data.
\end{itemize}
For the two fixed references, each graph is aligned once to the reference by Algorithm~\ref{alg:fw} and embedded as in Section~\ref{sec:fw-features}; nothing is learned. We then measure, as in Table~\ref{tab:pair}, how well the resulting distances agree with pairwise fGOT, and how well they classify and cluster the graphs.

\begin{table}[h]
\centering
\resizebox{\textwidth}{!}{%
\begin{tabular}{lcccccccccccc}
\toprule
& \multicolumn{3}{c}{rel.\ error (\%)} & \multicolumn{3}{c}{Spearman} & \multicolumn{3}{c}{SVM accuracy (\%)} & \multicolumn{3}{c}{clustering accuracy (\%)}\\
\cmidrule(lr){2-4}\cmidrule(lr){5-7}\cmidrule(lr){8-10}\cmidrule(lr){11-13}
dataset & learned & random & trivial & learned & random & trivial & learned & random & trivial & learned & random & trivial\\
\midrule
MUTAG (labels) & $\mathbf{3.5}$ & $15.8$ & $44.5$ & $\mathbf{0.988}$ & $0.900$ & $0.542$ & $\mathbf{84.8\pm7.6}$ & $83.2\pm6.9$ & $81.4\pm7.5$ & $73.9\pm0.0$ & $\mathbf{76.0\pm0.4}$ & $65.4\pm0.0$\\
PTC-MR (labels) & $4.7$ & $\mathbf{4.0}$ & $15.1$ & $\mathbf{0.986}$ & $0.971$ & $0.854$ & $59.4\pm6.4$ & $\mathbf{61.6\pm7.0}$ & $55.1\pm7.5$ & $55.5\pm0.0$ & $\mathbf{55.8\pm0.4}$ & $54.9\pm0.0$\\
PROTEINS (labels) & $\mathbf{3.2}$ & $9.3$ & $13.2$ & $\mathbf{0.998}$ & $0.984$ & $0.967$ & $\mathbf{74.6\pm3.5}$ & $74.0\pm3.9$ & $72.7\pm4.0$ & $62.4\pm0.1$ & $58.1\pm1.6$ & $\mathbf{65.3\pm0.0}$\\
PROTEINS-F (attributes) & $\mathbf{2.8}$ & $7.4$ & $17.7$ & $\mathbf{0.998}$ & $0.987$ & $0.936$ & $\mathbf{74.7\pm3.3}$ & $72.5\pm3.9$ & $70.9\pm4.4$ & $\mathbf{58.4\pm0.0}$ & $\mathbf{58.4\pm0.0}$ & $\mathbf{58.4\pm0.0}$\\
IMDB-BINARY (degrees) & $\mathbf{1.3}$ & $17.3$ & $12.9$ & $\mathbf{0.997}$ & $0.949$ & $0.896$ & $\mathbf{72.7\pm3.6}$ & $71.8\pm4.3$ & $67.0\pm4.9$ & $53.9\pm0.0$ & $53.1\pm0.2$ & $\mathbf{54.8\pm0.0}$\\
\midrule
Mean & $\mathbf{3.1}$ & $10.8$ & $20.7$ & $\mathbf{0.993}$ & $0.958$ & $0.839$ & $\mathbf{73.2}$ & $72.6$ & $69.4$ & $\mathbf{60.8}$ & $60.3$ & $59.8$\\
\bottomrule
\end{tabular}}
\caption{Choice of reference. Relative error and Spearman correlation against pairwise fGOT over all pairs; SVM: mean $\pm$ SD over 30 test folds; clustering: mean $\pm$ SD over 10 seeds of spectral clustering. For the random reference, the three seeds are averaged (agreement) or pooled (accuracies). Bold: best value in each row.}
\label{tab:ablation}
\end{table}

\textbf{Agreement with fGOT.} The learned barycenter approximates fGOT best. It has the highest Spearman correlation with pairwise fGOT on every dataset (0.986--0.998, against 0.900--0.987 for a random graph and 0.542--0.967 for the trivial reference), and the lowest mean relative error (3.1\%, against 10.8 and 20.7\%). The only exception is PTC-MR, where a random graph has a slightly lower relative error (4.0 against 4.7\%). %
\textbf{Accuracy.} Classification is less sensitive to the reference. The barycenter has the highest mean SVM accuracy (73.2\%); a random graph is close (72.6\%, within 2.2 points on every dataset), and the trivial reference is clearly worse (69.4\%, 1.9--5.7 points lower on every dataset). Clustering hardly changes (60.8, 60.3 and 59.8\%), because it is close to the majority-class rate on most of these datasets (Table~\ref{tab:pair}).

\end{document}